\documentclass{article}

\PassOptionsToPackage{numbers,sort&compress}{natbib}
\usepackage[preprint]{neurips_2026}

\ifx\XeTeXrevision\undefined
  \usepackage[utf8]{inputenc}
\fi
\usepackage[T1]{fontenc}
\usepackage{microtype}
\usepackage{amsfonts,amsmath,amssymb,amsthm}
\usepackage{nicefrac}
\usepackage{booktabs}
\usepackage{multirow}
\usepackage{array}
\usepackage{tabularx}
\usepackage{graphicx}
\usepackage{subcaption}
\usepackage{xcolor}
\usepackage{listings}
\usepackage{enumitem}
\usepackage[hyphens]{url}

\usepackage[
  colorlinks=true,
  linkcolor=blue!60!black,
  citecolor=teal!60!black,
  urlcolor=blue!60!black,
  pdftitle={Decision Robustness under Imperfect Evidence in Neuro-Symbolic Clinical Systems},
  pdfauthor={Zenan Huang, Chao Li, Zhihao Tang, Jiaqi Wu, Jun Zhao}
]{hyperref}

\definecolor{codebg}{HTML}{F8FAFC}
\definecolor{codeborder}{HTML}{CBD5E1}
\definecolor{kwcolor}{HTML}{1D4ED8}
\definecolor{typecolor}{HTML}{0F766E}
\definecolor{commentcolor}{HTML}{64748B}
\definecolor{strcolor}{HTML}{B45309}

\lstdefinelanguage{RustSpec}{
  sensitive=true,
  morekeywords={pub,fn,proof,spec,exec,let,if,else,match,return,struct,enum,const,requires,ensures,forall,matches,assert,true,false,i32,i64,bool,is,verus},
  morecomment=[l]{//},
  morecomment=[s]{/*}{*/},
  morestring=[b]"
}

\newcommand{\medrust}{\textsc{MedRust}}
\newcommand{\medlean}{\textsc{MedLean}}
\newcommand{\compat}{\texttt{compat}}
\newcommand{\strict}{\texttt{strict}}
\newcommand{\code}[1]{\texttt{#1}}

\title{Decision Robustness under Imperfect Evidence\\in Neuro-Symbolic Clinical Systems}

\author{%
  Zenan Huang$^{1,2}$ \quad
  Chao Li$^{2}$ \quad
  Zhihao Tang$^{2,3}$ \quad
  Jiaqi Wu$^{2}$ \quad
  Jun Zhao$^{2}$ \\[0.45em]
  \normalfont $^{1}$Beihang University \qquad
  $^{2}$JD Health International Inc. \qquad
  $^{3}$Tsinghua University \\[0.35em]
  \normalfont\footnotesize
  \texttt{zenanhuang@buaa.edu.cn} \quad
  \texttt{chaolee.xd@gmail.com} \quad
  \texttt{tzh@mail.tsinghua.edu.cn} \\
  \normalfont\footnotesize
  \texttt{2120230699@mail.nankai.edu.cn} \qquad
  \texttt{zhaojun10@jd.com}
}

\begin{document}
\maketitle

\begin{abstract}
Clinical decision systems must sometimes withhold a conclusion when evidence is incomplete or contradictory. They must also preserve a justified conclusion when the evidence strengthens. We study \emph{decision robustness under imperfect evidence} in neuro-symbolic systems that apply clinical rules to observations extracted by language models. We ask how a decision should respond to a specified change in evidence. In a probe of a deployed cancer staging system, increasing the positive axillary node count from nine to ten made a previously determinate classification unresolved. In a second probe, the system issued a definitive negative classification despite a positive node count. We introduce \medrust{}, a formally verified Rust framework that checks both single-input obligations on individual evidence states and relational obligations $C(z, z') \implies Q(f(z), f(z'))$ across paired inputs. An audit across eight cancer types reveals \textbf{22 distinct defects} in evidence handling and rule implementation. Full-corpus replay over all $1{,}102$ historical clinical states ($902$ distinct nodes, $3{,}306$ axis evaluations) achieves $100\%$ cross-engine agreement with zero regressions yet exposes \textbf{0/22} behavioral defects; meanwhile, across $800$ persisted breast and prostate extraction states ($2{,}400$ axes), $57.8\%$ of real observations are non-exact and repeated language-model runs drift on $19.3\%$--$30.1\%$ of axes---led by provenance shifts that flip the determinability boundary $23\times$--$26\times$ more often than exact stage codes. On $3{,}555$ real-anchored paired inputs spanning six evidence-change operator families, deployed rules satisfy $100\%$ of core-evidence removal ($521/521$) yet fail $35.6\%$ ($1{,}079/3{,}034$) of populated-field obligations ($69.6\%$ overall; vs.\ $49.4\%$ always-same and $25.5\%$ always-abstain), whereas \medrust{} (\strict{}) achieves $100.0\%$ ($0$ violations). Formally proving $267$ verification conditions in Verus (including $22$ universal relational theorems \code{R01}--\code{R22}) in $3.08\,\text{s}$ detects all $22/22$ production defects and $16/16$ non-tautological mutations ($38/38$, $0$ FP), whereas five-seed continuous random and metamorphic fuzzing plateau at $18.0/22$ due to four measure-zero nonpositive cutoffs. These results show why testing and verifying how decisions change with evidence exposes silent failures that agreement on historical records conceals.
\end{abstract}

\section{Introduction}
\label{sec:intro}

How should a clinical decision change when the evidence changes? Consider a rule engine that assigns a definitive nodal category to a patient with nine positive axillary lymph nodes. If a revised count raises that number to ten and all other findings remain fixed, the engine should still be able to assign a category under the same staging criteria. Now consider a record that reports three positive nodes but also marks nodal involvement as absent. Here, committing to a definitive negative category would conceal a conflict. In our audit of a deployed staging system, we observed both failures. The engine lost a supported conclusion in the first case and issued an unsupported one in the second.

This distinction matters wherever clinical decisions depend on evidence extracted from text. In neuro-symbolic systems, a language model reads clinical records and a symbolic engine applies explicit criteria to the resulting observations. Applications range from trial eligibility assessment~\citep{zhou2026verdict} to treatment planning~\citep{lu2026more}. A treatment rule may require documentation that a contraindication is absent. Removing that documentation can change whether the rule applies, whereas removing an unrelated observation may leave the decision fully determined. Earlier work has documented the risks of incomplete records in prescribing~\citep{berner2005data} and the difficulty of deciding when partial information suffices for a clinical judgment~\citep{watanabe2026clindet}. The significance of a change in evidence thus depends on the decision it informs.

Our earlier work, \medlean{}~\citep{tang2026medlean}, verified proposed treatments against clinical guidelines and checked whether a care plan omitted required actions. Its audit of $1{,}861$ oncology rules identified $362$ for which treating an unknown condition as false could permit an action that three-valued reasoning would defer. Preserving the distinction between unknown and false addresses this \emph{negative-default leakage}. Both failures above occur even when the relevant fields are populated. In one, the problem emerges only by comparing two valid inputs. In the other, two populated fields jointly invalidate a conclusion. These cases motivate a separate question. \emph{Under what changes to the evidence must a decision remain determinate, change in a prescribed direction, or give way to uncertainty?}

We call this property \textbf{decision robustness under imperfect evidence}. Robustness requires the response specified for each change. An engine that always returns the same answer would fail whenever new evidence invalidates that answer. Conversely, an engine that always abstains would discard decisions that remain justified. We distinguish two complementary obligations for a decision function $f$ operating on structured evidence $z$. A \emph{single-input obligation} constrains what $f(z)$ may conclude, for example by requiring a conflict response to mutually exclusive observations. A \emph{relational obligation} compares two inputs $z$ and $z'$:
\begin{equation}
  C(z, z') \implies Q\bigl(f(z), f(z')\bigr).
  \label{eq:relational-obligation}
\end{equation}
Here $C$ specifies the allowed change and the clinical context held fixed, and $Q$ specifies the required relationship between outputs. For the nodal count example, $C$ increases only the positive axillary count under the pathological staging conditions in Listing~\ref{lst:verus-theorems}. The corresponding $Q$ requires both classifications to remain determinate and the second to rank at least as high as the first. Other decisions require their own response criteria. For treatment eligibility, removing evidence that rules out a contraindication may require deferral.

\begin{figure}[tbp]
  \centering
  \includegraphics[width=\textwidth]{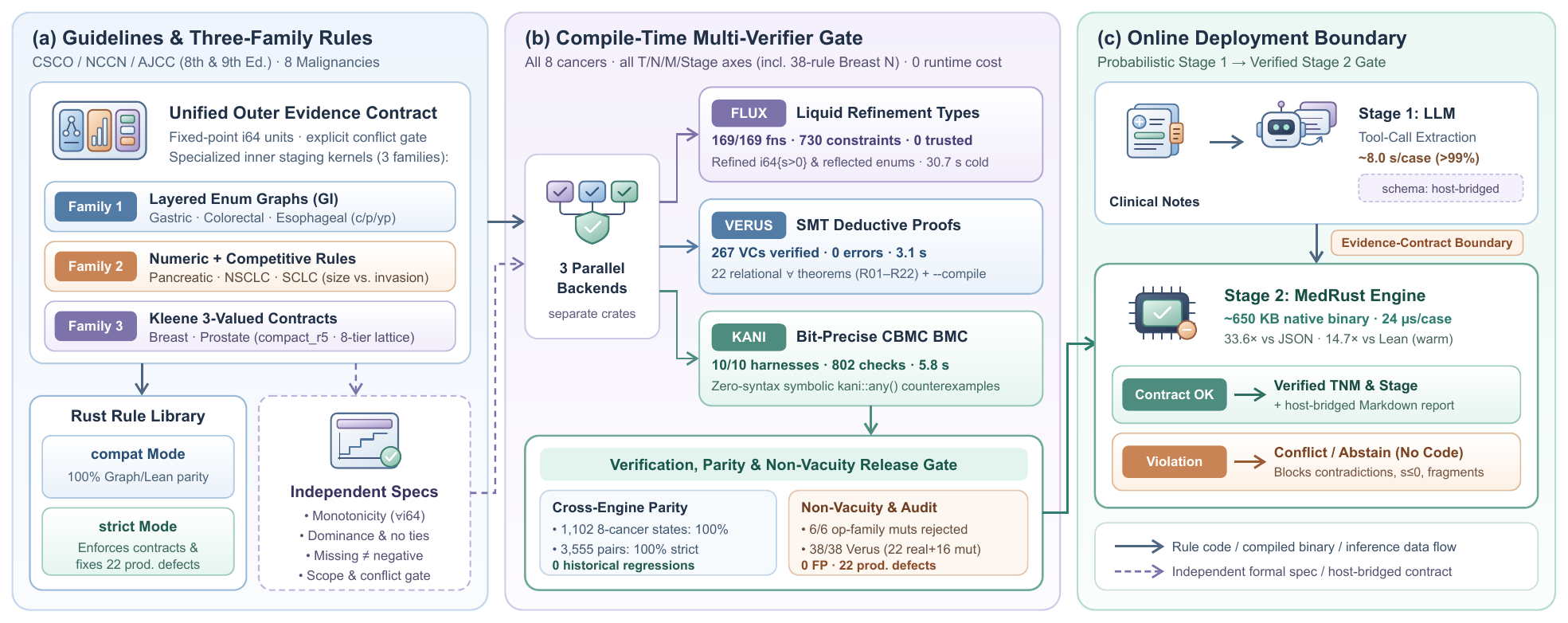}
  \caption{Evidence contracts in \medrust{}. (a)~Three families of staging rules share checks on structured evidence, implemented in dual \compat{}/\strict{} modes alongside independent single-input and relational specifications. (b)~Verus ($267$ VCs including $22$ relational theorems \code{R01}--\code{R22}), Kani, and Flux check corresponding Rust implementations during development with parity and non-vacuity release gates. (c)~At execution time, the $\sim 650\,\text{KB}$ verified engine checks the supplied observations; its guarantees do not extend to the accuracy of the language model's reading of the source record (Section~\ref{sec:discussion}).}
  \label{fig:arch}
\end{figure}

We develop \medrust{} to check these obligations against executable rules (Figure~\ref{fig:arch}). Building on work on clinical guideline verification~\citep{groot2009critiquing,perez2010guidelines} and evidence contracts~\citep{rai2026evidence}, we specify which observations justify a decision and how outputs should respond to changes in those observations. An \emph{evidence--rule mismatch} occurs when the engine applies a rule without the required evidence. Other failures arise even with valid evidence. In the opening example, an upper bound of nine left a gap in the rules for combined internal mammary and axillary involvement. The deployed engine returned \code{N3b} at nine and an unresolved result at ten. In \medrust{}, the \compat{} mode reproduces deployed behavior for auditing, and the \strict{} mode enforces the contracts. We verify the corrected count property across all admissible count pairs in the modeled domain, including pairs never seen in historical records.

We evaluate these ideas on tumor--node--metastasis (TNM) staging across eight cancer types. A stage can inform subsequent treatment selection, making staging a useful setting for studying decisions that become evidence for other decisions. Our evaluation audits both the staging rules themselves and the prevalence and anatomy of imperfect evidence and extraction drift in persisted production language-model runs, while leaving prospective estimation of how frequently downstream treatment recommendations would change to future clinical studies.

\paragraph{Contributions.}
\begin{itemize}[leftmargin=1.4em,itemsep=0.25em]
  \item \textbf{Decision Robustness Formalization Across Six Evidence-Change Operators.} We formulate decision robustness through complementary single-input checks on $f(z)$ and paired relational obligations $C(z, z') \implies Q(f(z), f(z'))$ across six operator families (\code{OP1}--\code{OP6}). This extends the missing-evidence analysis in \medlean{}~\citep{tang2026medlean} to populated-field conflicts, provenance degradation, nonpositive measurements, and changes that must preserve a determinate classification (Section~\ref{sec:framework}).
  \item \textbf{Full-Corpus Audit, 22 Production Defects, and Real LLM Drift Characterization.} Across all $1{,}102$ historical clinical states ($902$ nodes, $3{,}306$ axes) spanning eight cancers, deployed engines achieve $100\%$ cross-engine agreement yet expose $0/22$ distinct root-cause production defects ($40/89$ breast/prostate rules exercised). Auditing $800$ persisted multi-run extraction states ($2{,}400$ axes) shows that $57.8\%$ of real outputs are non-exact and provenance-dominated drift ($19.3\%$--$30.1\%$) triggers $23\times$--$26\times$ more determinability-boundary flips than hard exact-code flips (Sections~\ref{sec:rq1} and~\ref{sec:rq3}).
  \item \textbf{Two-Sided Paired Robustness Stress Test ($3{,}555$ Real-Anchored Pairs).} Across $3{,}555$ real-anchored clinical $(z, z')$ pairs, deployed rules already achieve $100\%$ compliance on core-evidence removal (\code{OP4}: $521/521$), confirming that pure missingness leakage is largely closed, yet fail $35.6\%$ ($1{,}079/3{,}034$) of populated-field obligations ($69.6\%$ overall, inducing $77$ dropped valid AJCC stages and $114$ strictly fabricated stages on unstageable cases). \medrust{} (\strict{}) achieves $3{,}555/3{,}555$ ($100.0\%$) with $0$ historical regressions (Section~\ref{sec:rq2}).
  \item \textbf{All-8-Cancer Multi-Verifier Proofs and Verification Methodology Benchmark.} We prove $267$ Verus VCs (including $22$ universal relational theorems \code{R01}--\code{R22}) in $3.08\,\text{s}$ alongside full eight-cancer Kani ($802$ checks) and Flux ($730$ constraints) suites with $6/6$ operator-family synchronous non-vacuity checks (Section~\ref{sec:verifiers}). Across all $22$ production defects and $16$ synchronous mutations, oracle-free relational invariants catch $8$ defects invisible to single-input checks, five-seed continuous fuzzing plateaus at $18.0/22$ on four measure-zero cutoffs, and Verus achieves $38/38$ ($100\%$) at $0$ FP (Sections~\ref{sec:rq4} and~\ref{sec:rq5}).
\end{itemize}

\section{Background and Clinical Staging Architecture}
\label{sec:background}

\subsection{Two-Stage Neuro-Symbolic Cancer Staging}
In the deployed MedWork TNM platform (implementing AJCC~8th~\citep{amin2017ajcc8}, IASLC/AJCC~9th~\citep{ramiporta2024iaslc9,tsao2025sclc9}, CSCO, and NCCN oncology guidelines), staging a patient record proceeds in two decoupled stages (Figure~\ref{fig:arch}c):
\begin{itemize}[leftmargin=1.4em,itemsep=0.2em]
  \item \textbf{Stage~1 (LLM Evidence Extraction).} An LLM reads unstructured clinical text (radiology, surgical pathology, endoscopy, or multidisciplinary consultation notes) and emits typed JSON feature dictionaries via schema-constrained tool calls, attaching verbatim text quotes for auditability. Depending on cancer complexity, Stage~1 executes $1$ to $7+$ tool calls per patient record.
  \item \textbf{Stage~2 (Deterministic Staging Engine).} A deterministic rule engine maps the extracted feature dictionary to per-axis classifications ($T$, $N$, $M$) and an anatomical stage group ($0$--$\text{IVC}$), accompanied by rule identifiers and uncertainty metadata.
\end{itemize}

Prior to \medrust{}, the platform maintained two parallel Stage~2 engines over shared evidence preprocessing: (1)~\emph{Original Graph~1.4.36}, a Python runtime interpreting declarative JSON staging graphs and registered Python rule modules; and (2)~\emph{Lean~2.0.2}, which compiles the JSON graphs and registered rules into a Lean~4~\citep{demoura2021lean4} binary (\code{tnm-lean}, $4.5\,\text{MB}$ on Apple Silicon) invoked from Python over stdin/stdout to guarantee bit-exact compilation of the source rule tables. Crucially, however, translating a JSON rule table faithfully into Lean~4 preserves any semantic bug already present in the rule table itself. Verifying \emph{guideline-level clinical invariants}---not merely compiler equivalence---requires stating independent mathematical specifications over the full input space.

\subsection{Why Eight Cancers Partition Into Three Rule Families}
A central architectural finding of our multi-cancer formalization is that forcing all malignancies into one homogeneous rule formalism degrades both clinical fidelity and proof clarity. Instead, the eight cancers with active evaluation cohorts naturally partition into \textbf{three domain-aligned rule families} (Table~\ref{tab:taxonomy}) that share a unified outer evidence-contract boundary while specializing their inner evaluation kernels:

\begin{table}[htbp]
  \centering
  \caption{Taxonomy of the three staging rule families across all eight evaluated cancers ($902$ distinct clinical nodes / $1{,}102$ states audited in full-corpus replay; $160$ deterministically sampled for cross-engine latency benchmarking).}
  \label{tab:taxonomy}
  \scriptsize
  \setlength{\tabcolsep}{3.5pt}
  \renewcommand{\arraystretch}{1.15}
  \begin{tabularx}{\textwidth}{@{}l l l r r >{\raggedright\arraybackslash}X@{}}
    \toprule
    \textbf{Rule Family} & \textbf{Cancer} & \textbf{Guideline} & \textbf{Nodes} & \textbf{States} & \textbf{Core Structural Characteristics} \\
    \midrule
    \multirow{3}{*}{\shortstack[l]{\textbf{Family 1}\\Layered Enum\\Graphs}}
      & Gastric & CSCO/AJCC 8th & 206 & 206 & Discrete invasion-layer \& node buckets; $c/p/yp$ split; \code{T3T4a}/\code{Nplus} enums \\
      & Colorectal & CSCO/AJCC 8th & 249 & 249 & Discrete invasion layers + tumor deposit (\code{N1c}) + \code{M1a/b/c} stratification \\
      & Esophageal & CSCO/AJCC 8th & 72 & 72 & Separate $c/p/yp$ stage tables; squamous/adeno grouping; \code{ypT0} edge \\
    \midrule
    \multirow{3}{*}{\shortstack[l]{\textbf{Family 2}\\Numeric +\\Competitive}}
      & Pancreatic & CSCO/AJCC 8th & 82 & 82 & Continuous \code{size\_cm} ($0.5/1/2/4\,\text{cm}$) + celiac/SMA invasion (\code{T4}) + integer nodes \\
      & NSCLC & IASLC/AJCC 9th & 50 & 50 & Continuous \code{size\_cm} ($1$--$7\,\text{cm}$) vs.\ invasion booleans; \code{N2a/b} \& \code{M1c1/2} \\
      & SCLC & IASLC/AJCC 9th$^\dagger$ & 43 & 43 & Same 9th-ed.\ competition + superficial bronchial wall \code{T1a} cap over size \\
    \midrule
    \multirow{2}{*}{\shortstack[l]{\textbf{Family 3}\\Kleene Rules}}
      & Breast & AJCC 8th & 100 & 200$^\ddagger$ & $55$ \code{compact\_r5} rules; mm cutoffs ($1.0/5.5/10.5/20.5/50.5$); Kleene \code{TriBool}; 8 tiers \\
      & Prostate & AJCC 8th & 100 & 200$^\ddagger$ & $34$ \code{compact\_r5} rules; incidental $\%$ ($5.0\%$); \code{scope}/\code{source}/\code{basis} contracts \\
    \midrule
    \textbf{Total} & \textbf{8 Cancers} & \textbf{AJCC 8th \& 9th} & \textbf{902} & \textbf{1{,}102} & \textbf{Unified outer evidence contract; specialized inner kernels} \\
    \bottomrule
  \end{tabularx}
  \vspace{0.25em}

  \raggedright\scriptsize{$^\dagger$Edition drift: Original~1.4.36 implements SCLC under AJCC~8th edition, whereas Lean~2.0.2 and \medrust{} implement IASLC/AJCC~9th edition~\citep{tsao2025sclc9} (\code{N2a}/\code{N2b} and \code{M1c1}/\code{M1c2}) aligned with the evaluation cohort features. $^\ddagger$Primary paired production benchmark spans $200$ breast + $200$ prostate states ($100$ nodes $\times 2$ runs); Section~\ref{sec:rq1} additionally audits all $6$ persisted runs ($800$ breast/prostate states, $2{,}400$ axes) for natural LLM drift.}
\end{table}

\begin{enumerate}[leftmargin=1.4em,itemsep=0.25em]
  \item \textbf{Family~1: Layered Enumerated Graphs (Gastric, Colorectal, Esophageal).} Hollow-organ gastrointestinal staging is governed primarily by discrete anatomical wall penetration (mucosa $\to$ submucosa $\to$ muscularis propria $\to$ subserosa $\to$ serosa $\to$ adjacent structures) and categorical nodal buckets rather than continuous tumor diameters. Representing these rules as algebraic Rust \code{enum} match tables makes exhaustiveness compiler-checked and stage-table completeness immediately verifiable.
  \item \textbf{Family~2: Numeric Thresholds and Multi-Feature Competition (Pancreatic, NSCLC, SCLC).} Solid parenchymal tumors combine continuous tumor dimensions (\code{size\_cm}) with competing anatomical invasion flags (celiac axis invasion, visceral pleura, main bronchus, separate tumor nodules) and exact integer counts (resected nodes or mediastinal stations). Here the dominant bug classes are missing positivity bounds (\code{size\_cm <= 0}), off-by-one cutoffs, missing-size asymmetries on invasion features, and silent overriding of mutually exclusive negative/positive flags.
  \item \textbf{Family~3: Evidence Contracts with Three-Valued Uncertainty (Breast, Prostate \code{compact\_r5}).} Real-world breast and prostate notes frequently arrive as fragmented biopsies, partial imaging reports, or post-neoadjuvant resections with unresolved residual carcinoma in situ. Consequently, staging cannot merely return a code or \code{None}; it must track \emph{provenance metadata} (\code{scope} $\in \{\text{AxisReport}, \text{ExplicitConclusion}, \text{Fragment}, \text{Missing}\}$; \code{source} $\in \{\text{Resection}, \text{Biopsy}, \text{Imaging}, \text{DRE}, \dots\}$; \code{basis} $\in \{\text{Clinical}, \text{Pathological}\}$), Kleene three-valued logic~\citep{kleene1952introduction} (\code{TriBool} $\in \{\text{Missing}, \text{False}, \text{True}\}$), and an eight-tier output lattice: \code{Exact}, \code{Coarse}, \code{FiniteRange} (e.g., \code{T0|Tis(DCIS)}, \code{N1mi|N1a}), \code{Bounded} ($\ge\text{N1}$), \code{ExplicitNotAssessable}, \code{Conflict}, \code{ConflictRules}, and \code{Unknown}.
\end{enumerate}

Forcing Family~1 cancers through Family~3's eight-tier Kleene lattice would bloat proofs with unused provenance dimensions, whereas flattening Family~3 into Family~1's single-code outputs would erase clinically critical uncertainty distinctions (as confirmed by the prototype regression we expose in Section~\ref{sec:rq1}). Unifying only the outer evidence-contract discipline while preserving domain-faithful inner kernels keeps both specifications and proofs concise.

\section{The \medrust{} Evidence-Contract Framework}
\label{sec:framework}

\subsection{Exact Fixed-Point Numeric Modeling}
Floating-point arithmetic (\code{f64}) complicates both SMT deduction and boundary consistency across languages (e.g., decimal \code{5.5} vs.\ binary representation near AJCC rounding thresholds). \medrust{} maps all continuous clinical measurements at the host boundary into signed $64$-bit fixed-point integers (\code{i64}) using exact scaling factors:
\begin{itemize}[leftmargin=1.4em,itemsep=0.15em]
  \item Breast invasive tumor and nodal deposit diameters: nanometer-scale integers ($1\,\text{mm} = 10^6$ units in Verus; $1\,\text{mm} = 10^3\,\mu\text{m}$ in Kani/Flux), encoding AJCC~8th rounding cutoffs exactly at $1.0$, $5.5$, $10.5$, $20.5$, and $50.5\,\text{mm}$ (\code{T1mi}--\code{T3}) and $0.2$ / $2.0\,\text{mm}$ (ITC / micrometastasis).
  \item Prostate incidental resection tumor percentage: exact scaled integers ($1\% = 10^6$ in Verus, \code{PCT\_T1A\_MAX} $= 5{,}000{,}000$ for $5.0\%$; $1\% = 10^2$ in Kani/Flux).
  \item Pancreatic, NSCLC, and SCLC tumor diameters: thousandths of a centimeter ($1\,\text{cm} = 10^3$ units, e.g., $0.5\,\text{cm} \mapsto 500$, $4.0\,\text{cm} \mapsto 4000$).
\end{itemize}
Sentinel negative values (or explicit boolean presence guards \code{has\_size}) cleanly separate \emph{absent} measurements from \emph{present-but-nonpositive} measurements ($s \le 0$), enabling SMT solvers to quantify universally over the entire \code{i64} domain without floating-point theory overhead.

\subsection{Dual-Mode Architecture: \compat{} vs.\ \strict{}}
Replacing a clinical rule engine in production carries a dual risk: an unverified rewrite can introduce subtle regressions on real patients, while blindly cloning legacy behavior preserves hidden production bugs. \medrust{} resolves this tension via a \textbf{dual-mode design} inside the same verified codebase:
\begin{itemize}[leftmargin=1.4em,itemsep=0.2em]
  \item \textbf{\compat{} mode} faithfully models the exact control flow, priority table, and known edge behaviors of the deployed Graph~1.4.36 and Lean~2.0.2 engines. We use \compat{} both to prove $100\%$ behavioral parity on historical clinical cohorts and as the live target for auditing production defects against independent clinical theorems.
  \item \textbf{\strict{} mode} enforces the complete catalog of single-input and relational clinical obligations---rejecting nonpositive measurements, isolating contradictory feature pairs into explicit \code{Conflict} tiers, resolving priority ties, restoring monotonicity, and closing stage-table omissions---while being regression-checked to guarantee zero unintended changes on valid historical clinical records.
\end{itemize}

\subsection{Single-Input and Relational Decision-Robustness Obligations}
To operationalize Equation~\eqref{eq:relational-obligation} across all eight cancers, \medrust{} organizes clinical safety into \textbf{six evidence-change operator families (\code{OP1}--\code{OP6})} spanning both sides of decision robustness---guarding against \emph{under-commitment/collapse} when evidence strengthens or remains clinically orthogonal (\code{OP1}--\code{OP3}), and guarding against \emph{over-commitment} when evidence is removed, provenance degrades, or fields conflict (\code{OP4}--\code{OP6})---as summarized in Table~\ref{tab:operators}.

\begin{table}[htbp]
  \centering
  \caption{Taxonomy of six evidence-change operator families (\code{OP1}--\code{OP6}) linking two-sided decision robustness obligations $C(z, z') \implies Q(f(z), f(z'))$ to our $22$ explicit Verus relational theorems (\code{R01}--\code{R22}, full catalog in Appendix~\ref{app:relational}).}
  \label{tab:operators}
  \scriptsize
  \setlength{\tabcolsep}{3.5pt}
  \renewcommand{\arraystretch}{1.14}
  \begin{tabularx}{\textwidth}{@{}l l l >{\hsize=1.18\hsize\raggedright\arraybackslash}X >{\hsize=0.82\hsize\raggedright\arraybackslash}X@{}}
    \toprule
    \textbf{Operator} & \textbf{Failure Guarded} & \textbf{Theorems} & \textbf{Allowed Evidence Change $C(z, z')$} & \textbf{Required Response $Q(f(z), f(z'))$} \\
    \midrule
    \code{OP1} Strengthening & Under-commit & \code{R01, R02, R15, R18, R20} & Strictly increase tumor size, invasion depth, or positive node count ($s_1 \le s_2$, $c_1 \le c_2$) & Remains determinate; $\mathrm{rank}(f(z)) \le \mathrm{rank}(f(z'))$ (no collapse) \\
    \code{OP2} Dominance / Stage & Under-commit & \code{R03, R12--R14, R16, R18} & Add dominant feature (\code{N3c}, \code{T4} arterial, \code{M1}) or valid stage row (\code{ypT0}, \code{T2a} w/o size) & Emits dominating stage; zero \code{ConflictRules} tie or \code{None} drop \\
    \code{OP3} Non-Interference & Under-commit & \code{R04, R11, R13, R14, R20} & Perturb inactive-mode fields, orthogonal axis, superficial cap, or \code{local\_extent=Uncertain} & Exact invariance: $f(z') = f(z)$ \\
    \midrule
    \code{OP4} Core Removal & Over-commit & \code{R08, R22} & Remove core anatomical/metastatic evidence or post-neo DCIS exclusion & Abstains (\code{Unknown}/\code{MX}) or widens to \code{FiniteRange}; never negative \\
    \code{OP5} Provenance Deg. & Over-commit & \code{R05--R07} & Degrade \code{scope} to \code{Fragment}, \code{source} off \code{Resection}, or M0 \code{basis} off \code{Clinical} & Strictly withholds exact TNM code (conservative deferral) \\
    \code{OP6} Conflict / Corrupt & Over-commit & \code{R09, R10, R17, R19, R21} & Inject semantic contradiction (\code{P03}--\code{P07}, \code{PA/NL/SC-D2/3}) or measurement $\le 0$ & Isolates explicit \code{Conflict} (or no emitted code); blocks Stage \\
    \bottomrule
  \end{tabularx}
\end{table}

Concretely, across the structured input space $\mathcal{X}$, these six operator families instantiate seven foundational clinical invariant classes verified across all eight cancers:
\begin{enumerate}[leftmargin=1.4em,itemsep=0.22em]
  \item \textbf{Mode and Branch Isolation (\code{OP3}).} Clinical ($c$), pathological ($p$), and post-neoadjuvant ($yp$) paths never leak across modes: perturbing inactive-mode fields leaves $(T, N)$ invariant, pathological bladder-neck invasion never fires under clinical prostate staging, and clinical gastric staging never fabricates \code{cT0}.
  \item \textbf{Missing-Never-Negative Fabrication (\code{OP4}).} Whenever a core anatomical state is \code{Missing}, the engine never emits a negative classification (\code{T0}, \code{N0}, \code{M0}, or \code{cM0}):
  \begin{equation}
    \forall x \in \mathcal{X},\quad \mathrm{core\_state}(x) = \mathsf{Missing} \implies \neg \mathrm{IsNegative}(\mathrm{code}(f_{\text{strict}}(x))).
  \end{equation}
  \item \textbf{Gap-Free Numeric Partitioning and Global Monotonicity (\code{OP1}, \code{OP6}).} Over strictly positive tumor diameters $0 < s_1 \le s_2$ and positive axillary node counts $1 \le c_1 \le c_2$, numeric staging partitions $(0,+\infty)$ with zero gaps and satisfies monotone severity ranking:
  \begin{equation}
    \forall s_1, s_2 \in \mathbb{Z},\quad 0 < s_1 \le s_2 \implies \mathrm{rank}(f_{\text{strict}}(s_1)) \le \mathrm{rank}(f_{\text{strict}}(s_2)),
  \end{equation}
  while any present nonpositive measurement ($s \le 0$) must never yield a valid tumor stage.
  \item \textbf{Priority Dominance and Tie-Freedom (\code{OP2}).} Higher-severity anatomical findings strictly dominate lower-severity findings across all combinations, and no input may trigger an ambiguous rule-priority tie (\code{ConflictRules}):
  \begin{equation}
    \forall x \in \mathcal{X}_{\text{breast-N}},\quad \mathrm{tier}(f_{\text{strict}}(x)) \neq \mathsf{ConflictRules},
  \end{equation}
  while distant metastasis \code{M1}/\code{M1a--c2} strictly dominates overall stage into Stage~IV/IVA/IVB/IVC across all valid $(T,N)$ combinations.
  \item \textbf{Scope, Source, and Basis Provenance Contracts (\code{OP5}).} Under incomplete report scope (\code{Fragment} or \code{Missing}), the engine blocks negative calls (\code{T0}, \code{Tis}, \code{N0}, \code{N0(i+)}, \code{M0}, \code{cM0}) and organ-confined/size-only claims; pathological/$yp$ breast size-based staging requires \code{source = Resection}; and \code{M0}/\code{cM0} requires \code{basis = Clinical}.
  \item \textbf{Universal Conflict Isolation (\code{OP6}).} Both upstream extraction conflicts and intra-axis semantic contradictions---such as \code{no\_distant\_mets = true} paired with a positive metastasis flag, or \code{node\_state = negative} paired with \code{pos\_axillary\_count > 0}---immediately short-circuit to \code{Conflict} with zero emitted TNM code and block dependent overall Stage assignment.
  \item \textbf{Stage-Table Completeness and Post-Neoadjuvant Uncertainty Fidelity (\code{OP2}, \code{OP4}).} Valid $(T,N,M)$ triples---such as esophageal \code{ypT0 N1 M0} $\to$ \code{IIIA} and \code{ypT0 N2 M0} $\to$ \code{IIIB}---never drop to unstageable \code{None}, and removing explicit DCIS exclusion on post-neoadjuvant breast \code{ypT0} strictly widens \code{Exact(T0)} to \code{FiniteRange(T0|Tis(DCIS))} rather than collapsing to \code{T0}.
\end{enumerate}

Listing~\ref{lst:verus-theorems} shows verbatim Verus proof obligations enforcing priority dominance, global nodal count monotonicity, and incidental prostate cutoff partitioning over unbounded \code{i64} inputs; Appendix~\ref{app:relational} catalogs all $22$ explicit relational theorems (\code{R01}--\code{R22}) proved across all eight cancers.

\begin{lstlisting}[float=htbp,caption={Verbatim Verus proof obligations from the Breast/Prostate verification suite proving supraclavicular dominance (\code{P01}/\code{R03}), global axillary nodal monotonicity (\code{P02}/\code{R02}, \code{M05}), and prostate incidental percentage partitioning (\code{P08}/\code{P09}/\code{R04}/\code{R10}, \code{M06}) over all \code{i64} values.},label={lst:verus-theorems}]
// Theorem 3 / R03: Supraclavicular (N3c) dominates ALL site combinations (catches P01 tie).
pub proof fn lemma_breast_n_strict_supraclavicular_dominates(inp: BreastNInput)
    requires
        active_mode(inp.mode), !breast_n_strict_conflict(inp),
        inp.state is Positive, inp.sites_known, inp.has_supraclavicular,
    ensures
        spec_breast_n_strict(inp) == res_exact(Code::N3c),
{}

// Theorem 5 / R02: Pathological/yp macro staging is monotonic for ALL 1 <= c1 <= c2
// across axillary-only AND internal-mammary+axillary cases (catches P02 9->10 drop).
pub proof fn lemma_breast_n_strict_monotonic_axillary_count(inp1: BreastNInput, c2: i64)
    requires
        path_or_yp(inp1.mode), full_scope(inp1.scope),
        inp1.state is Positive, inp1.sites_known, inp1.has_axillary,
        is_macro(inp1), !breast_n_strict_conflict(inp1),
        1 <= inp1.pos_axillary_count <= c2,
        !inp1.has_internal_mammary || !(inp1.im_detection is Missing),
    ensures ({
        let inp2 = BreastNInput { pos_axillary_count: c2, ..inp1 };
        let r1 = spec_breast_n_strict(inp1);
        let r2 = spec_breast_n_strict(inp2);
        r1.kind is Exact && r2.kind is Exact
            && breast_n_rank(r1.code) <= breast_n_rank(r2.code)
    }),
{}

// Theorem 8 / R04 & R10: Prostate incidental % partition on (0, +inf); 0% never yields T1a.
pub proof fn lemma_prostate_t_incidental_partition(
    scope: Scope, source: Source, extent: ProstateExtent, pct: i64,
)
    requires extent is Missing || extent is OrganConfined || extent is Uncertain,
    ensures ({
        let inp = ProstateTInput {
            mode: Mode::Clinical, primary: ProstatePrimary::Confirmed, extent, scope, source,
            palpable: TriBool::False, discovery: DiscoveryMethod::IncidentalResection,
            lobe: LobeExtent::Missing, incidental_pct: pct, extraction_conflict: false,
        };
        let r = spec_prostate_t_strict(inp);
        (pct <= 0 ==> !has_emitted_code(r))
            && (0 < pct <= PCT_T1A_MAX ==> r == res_exact(Code::T1a))
            && (pct > PCT_T1A_MAX ==> r == res_exact(Code::T1b))
    }),
{}
\end{lstlisting}

\section{Multi-Verifier Formalization: Verus, Kani, and Flux}
\label{sec:verifiers}

Modern Rust formal verification offers three distinct paradigms: SMT-backed deductive verification (\textbf{Verus}), bit-precise bounded model checking (\textbf{Kani}), and liquid refinement typing (\textbf{Flux}). Because clinical rule engines combine algebraic enumerations, piecewise integer intervals, and cross-field relational contracts, we formalized all eight cancers and all T/N/M/Stage axes---including the complete $38$-rule breast N Kleene lattice, the \code{P13} \code{M0} clinical-basis gate, and the $22$ explicit relational theorems \code{R01}--\code{R22} in Verus---across all three verifiers (Table~\ref{tab:verifiers}) to evaluate verification coverage, ergonomics, non-vacuity, and practical trade-offs.

\begin{table}[htbp]
  \centering
  \caption{Verification results across all eight cancers and all T/N/M/Stage axes (including the complete $38$-rule breast N lattice) for Verus, Kani, and Flux on Apple Silicon, with non-vacuity negative-mutation checks. All three suites pass with $0$ errors, $0$ failures, and $0$ trusted escapes.}
  \label{tab:verifiers}
  \scriptsize
  \setlength{\tabcolsep}{3.5pt}
  \renewcommand{\arraystretch}{1.15}
  \begin{tabularx}{\textwidth}{@{}l >{\hsize=0.84\hsize\raggedright\arraybackslash}X r >{\hsize=1.16\hsize\raggedright\arraybackslash}X r r@{}}
    \toprule
    \textbf{Verifier} & \textbf{Paradigm \& Toolchain} & \textbf{LOC$^\star$} & \textbf{Verification Scope (All 8 Cancers, All Axes)} & \textbf{Time} & \textbf{Neg.\ Mut.} \\
    \midrule
    \textbf{Verus} & SMT deductive verification (\code{0.2026.12.13} + Z3 \code{4.16.0}) & 4{,}545 & \textbf{267 verified, 0 errors} (91 BP [\code{R01--R10}] + 176 GI/Panc/Lung [\code{R11--R22}] VCs); native bins & 3.08\,s & Rej.\ 6/6$^\ddagger$ \\
    \textbf{Kani} & Bit-precise BMC (\code{0.68.0} + CBMC \code{6.11.0}) & 1{,}711 & \textbf{10/10 harnesses PASS}, \textbf{802/802 CBMC checks}, 0 failures (symbolic \code{kani::any()}) & 5.83\,s & Rej.\ (1.98\,s) \\
    \textbf{Flux} & Liquid refinement types (\code{nightly-2026-11-23} + \code{fixpoint 0.9.6.3.9}) & 1{,}267 & \textbf{169/169 fns checked}, \textbf{730 constraints}, 0 trusted, 0 ignored & 30.66\,s$^\dagger$ & Rej.\ (33.09\,s) \\
    \bottomrule
  \end{tabularx}
  \vspace{0.25em}

  \raggedright\scriptsize{$^\star$Non-blank source lines (Verus relational suites comprise $1{,}956$ LOC for Breast/Prostate plus $2{,}589$ LOC for GI/Pancreatic/Lung, extending the $4{,}162$-LOC / $245$-VC baseline with $22$ explicit relational theorems \code{R01}--\code{R22}). $^\dagger$Cold check; cached incremental check completes in $0.50\,\text{s}$. $^\ddagger$In addition to rejecting the cross-verifier \code{PA-D1} mutation ($1.22\,\text{s}$), Verus rejects $6/6$ synchronous \code{spec+exec} non-vacuity probes spanning all six operator families \code{OP1}--\code{OP6} ($1.11$--$1.23\,\text{s}$ each; Appendix~\ref{app:relational}).}
\end{table}

\subsection{Expressing the Same Clinical Contract Across Three Paradigms}
Listing~\ref{lst:flux-kani} contrasts how Flux and Kani verify numeric positivity, monotonicity, and breast N nodal contracts alongside Verus's deductive proofs in Listing~\ref{lst:verus-theorems}.

\begin{lstlisting}[float=htbp,caption={Side-by-side excerpts of numeric cutoff, monotonicity, and positivity-guard verification in \textbf{Flux} (top, liquid refinement signatures in \code{flux\_verify/src/lib.rs}) and \textbf{Kani} (bottom, symbolic CBMC proof harness in \code{kani\_verify/src/lib.rs}).},label={lst:flux-kani}]
// --- Flux: Liquid Refinement Signatures (pancreatic T & breast N monotonicity) ---
#[spec(fn(s: i64{s > 0}) -> i32{r:
    ((s <= 500) => r == 1) && ((s > 500 && s < 1000) => r == 2)
    && ((s >= 1000 && s <= 2000) => r == 3) && ((s > 2000 && s <= 4000) => r == 4)
    && ((s > 4000) => r == 5) && (1 <= r && r <= 5)
})]
pub fn panc_size_tier(s: i64) -> i32 { ... }

#[spec(fn(
    has_im: bool,
    im_det: BpImDetection{!has_im || im_det != BpImDetection::Missing},
    c1: i64{c1 >= 1}, c2: i64{c1 <= c2}
))]
pub fn proof_breast_n_axillary_monotone(
    has_im: bool, im_det: BpImDetection, c1: i64, c2: i64,
) {
    flux_rs::assert(breast_n_macro_ax_tier(has_im, im_det, c1)
                 <= breast_n_macro_ax_tier(has_im, im_det, c2));
}

// --- Kani: Zero-Annotation Symbolic Harness (NSCLC monotonicity & NL-D1 guard) ---
#[kani::proof]
fn verify_nsclc_contracts() {
    let s1: i64 = kani::any(); let s2: i64 = kani::any();
    if s1 > 0 && s1 <= s2 {
        assert!(lung_t_rank(eval_nsclc_t(size_only(s1), true))
             <= lung_t_rank(eval_nsclc_t(size_only(s2), true)));
    }
    if s1 <= 0 { // NL-D1: compat reproduces T1a bug; strict isolates Conflict
        assert!(eval_nsclc_t(size_only(s1), false) == LungT::T1a);
        assert!(eval_nsclc_t(size_only(s1), true)  == LungT::Conflict);
    }
}
\end{lstlisting}

\subsection{Non-Vacuity Verification and Practitioner Insights}
A persistent risk in formal verification is \emph{vacuous truth}---proofs that pass because of an over-constrained precondition, an ignored function, or a \code{trusted} escape hatch. Beyond verifying $0$ trusted and $0$ ignored functions in Flux, we perform two layers of automated \textbf{non-vacuity negative-mutation testing}: (1)~across all three verifiers (\code{run\_all\_verifiers.py}), injecting production defect \code{PA-D1} (deleting the \code{size\_x1000 <= 0} guard from strict pancreatic T) into temporary copies causes Verus ($1.22\,\text{s}$), Kani ($1.98\,\text{s}$), and Flux ($33.09\,\text{s}$) to fail decisively; and (2)~across all six relational operator families (\code{OP1}--\code{OP6}), injecting one synchronous \code{spec + exec} defect per family (\code{NV-OP1}--\code{NV-OP6}: \code{P02} monotonicity cap, \code{GI-03} \code{ypT0} omission, \code{P09} \code{Uncertain} drop, \code{M08} DCIS widening collapse, \code{P13} \code{M0} basis drop, and \code{PA-D1} positivity drop) causes Verus to reject \textbf{6/6 (100\%)} with $2$--$4$ verification errors each in $1.11$--$1.23\,\text{s}$ (Appendix~\ref{app:relational}).

Engineering all three suites side by side across all eight cancers yielded four concrete insights for medical systems builders:
\begin{enumerate}[leftmargin=1.4em,itemsep=0.2em]
  \item \textbf{Verus excels at relational theorems and verified binary compilation.} Universal relational properties across input pairs $C(z, z') \implies Q(f(z), f(z'))$ and exact \code{spec}-to-\code{exec} refinement fit Verus naturally: all $267$ VCs across all eight cancers verify in $3.08\,\text{s}$, and \code{verus -{}-compile} emits the exact verified native executables (\code{medrust\_tnm}, \code{medrust\_gi\_lung}) used in our parity and latency evaluations. The primary engineering cost is maintaining mirrored \code{spec fn} and \code{exec fn} definitions ($4{,}545$ total LOC including CLI drivers and relational theorems), annotating quantifier triggers (\code{\#[trigger]}), and using \code{matches!} instead of \code{PartialEq::eq} on enums inside verified \code{exec} bodies.
  \item \textbf{Kani provides the lowest-friction bug finder and caught a specification oversight of our own.} Because Kani requires zero syntax changes to production Rust code (only \code{\#[cfg\_attr(kani, derive(kani::Arbitrary))]} and \code{\#[kani::proof]} harnesses), it verified $802$ bit-precise checks (including arithmetic overflow, panic freedom, and all $38$ breast N rules in \code{verify\_breast\_n\_contracts}) across all eight cancers in $5.83\,\text{s}$. On our very first run of \code{verify\_breast\_contracts}, Kani automatically surfaced a counterexample in our own Breast~M harness where \code{BpScope::Missing} had been omitted from the \code{else if} scope-blocking assertion---demonstrating the practical value of concrete CBMC counterexamples during specification authoring.
  \item \textbf{Flux achieves the tightest type-level integration with the smallest specification footprint.} Embedding refined domains such as \code{i64\{s > 0\}} and reflected algebraic enums directly into Rust signatures required only $1{,}267$ non-blank LOC across all eight cancers and all axes with $0$ trusted escapes and $0.50\,\text{s}$ cached incremental re-checking. Its trade-offs are slower cold SMT checking ($30.66\,\text{s}$ once the $14$-parameter breast N refinement signature is included) and dependence on a pinned nightly toolchain plus \code{liquid-fixpoint}.
  \item \textbf{Toolchain fragmentation currently prevents a single-source unified crate.} Verus (\code{rustc 1.100.1}), Kani (\code{nightly-2026-08-21}), and Flux (\code{nightly-2026-11-23}) each require distinct compiler forks or pinned nightlies. Consequently, our current prototype maintains semantically matched crates rather than one single-source crate checked by all three backends simultaneously (discussed further in Section~\ref{sec:discussion}).
\end{enumerate}

\section{Empirical Evaluation}
\label{sec:eval}

Our evaluation addresses five research questions aligned with decision robustness under imperfect evidence:
\begin{itemize}[leftmargin=1.4em,itemsep=0.15em]
  \item \textbf{RQ1 (Full-Corpus Parity \& Natural LLM Evidence Drift):} Do historical cohorts expose deployed boundary defects without regressions, and how prevalent are imperfect evidence and extraction drift across repeated production LLM runs?
  \item \textbf{RQ2 (Two-Sided Paired Decision Robustness):} How do trivial baselines, deployed rules (\compat{}), and \medrust{} (\strict{}) perform on real-anchored paired obligations $C(z, z') \implies Q(f(z), f(z'))$ across core removal (\code{OP4}) versus populated-field changes (\code{OP1}--\code{OP3}, \code{OP5}--\code{OP6})?
  \item \textbf{RQ3 (Production Defect Audit):} What real defects exist at the evidence boundary of deployed staging engines across all eight cancers?
  \item \textbf{RQ4 (Verification Methodology \& Oracle-Free Complementarity):} How do historical replay, oracle-free single-input vs.\ relational invariants, coarse grids, five-seed continuous random/metamorphic fuzzing, and Verus compare across all $22$ production defects and $16$ synchronous mutations?
  \item \textbf{RQ5 (Efficiency \& End-to-End Bottlenecks):} What are the pure-rule, per-case standalone, and full Stage~1 + Stage~2 latency profiles of JSON/Python, Lean~4, and \medrust{}?
\end{itemize}

All experiments reuse persisted structured clinical extractions with zero new online LLM API calls, and leave the delivered Graph~1.4.36 and Lean~2.0.2 packages strictly unmodified (confirmed via \code{tnm-shared/sync.py}: all $5$ shared evidence files match identically). All benchmarks were executed on an Apple Silicon workstation.

\subsection{RQ1: Full-Corpus Parity and Natural LLM Evidence Drift}
\label{sec:rq1}

\paragraph{Full-Corpus 8-Cancer Replay ($1{,}102$ States / $902$ Nodes / $3{,}306$ Axes).}
We first replayed \emph{every} stored structured clinical state across all eight cancer evaluation corpora ($206$ gastric, $249$ colorectal, $72$ esophageal, $82$ pancreatic, $50$ NSCLC, $43$ SCLC, $200$ breast [$100$ nodes $\times 2$ production runs], and $200$ prostate [$100$ nodes $\times 2$ runs]) against Graph~1.4.36, native Apple Silicon Lean~2.0.2, \medrust{} (\compat{}), and \medrust{} (\strict{}). As summarized in Table~\ref{tab:multicancer-parity}, all four engines achieve \textbf{1,102/1,102 (100.0\%)} exact agreement on T, N, M, and Stage (plus \code{tier\_kind} and \code{lower\_bound} in breast and prostate), with \textbf{0 historical regressions} when enabling \strict{}. Yet full-corpus replay exposes \textbf{0/22} behavioral production defects (\code{strict != compat} on $0/1{,}102$ states; and across all $1{,}502$ stored extractions including all six persisted breast/prostate runs below, still $0/1{,}502$). Intriguingly, the audit uncovered \textbf{3 real breast structural near-misses for \code{P10}} (\code{BR\_169AF23525D0CD6E} once and \code{BR\_B4364CFEB5CF31D3} twice: \code{mode=pathological}, \code{primary=invasive}, \code{extent=size\_based}, \code{source=biopsy/clinical\_report}) that avoided emitting a fabricated pathological T stage \emph{only} because \code{scope=fragment} and \code{size\_mm=None} coincided in those notes.

\begin{table}[htbp]
  \centering
  \caption{Full-corpus cross-engine parity across all eight cancers ($1{,}102$ states / $902$ distinct nodes / $3{,}306$ axis evaluations; elapsed $15.56\,\text{s}$). All four engines agree $100\%$ with $0$ \strict{} regressions and $0/22$ behavioral defects exposed.}
  \label{tab:multicancer-parity}
  \scriptsize
  \setlength{\tabcolsep}{3.5pt}
  \renewcommand{\arraystretch}{1.12}
  \begin{tabularx}{\textwidth}{@{}l l r r c c c >{\raggedright\arraybackslash}X@{}}
    \toprule
    \textbf{Cancer} & \textbf{Fam.} & \textbf{Nodes} & \textbf{States} & \textbf{Graph=Lean$^\dagger$} & \textbf{\compat{}=Lean} & \textbf{\strict{}=Lean} & \textbf{Real Imperfect-Evidence Profile} \\
    \midrule
    Gastric & F1 & 206 & 206 & 206/206 & 206/206 & 206/206 & Unresolved axes: \code{M=77}, \code{T=3}; $p{=}166$, $yp{=}38$, $c{=}2$ \\
    Colorectal & F1 & 249 & 249 & 249/249 & 249/249 & 249/249 & Unresolved axes: \code{M=5}, \code{T=2}; $p{=}206$, $yp{=}38$, $c{=}5$ \\
    Esophageal & F1 & 72 & 72 & 72/72 & 72/72 & 72/72 & Unresolved: \code{T=3}, \code{N=1}; $yp{=}33$ (\code{ypT0} absent) \\
    Pancreatic & F2 & 82 & 82 & 82/82 & 82/82 & 82/82 & 74 sizes ($2.0$--$12.8\,\text{cm}$); $c{=}51$, $p{=}30$, $yp{=}1$ \\
    NSCLC & F2 & 50 & 50 & 50/50 & 50/50 & 50/50 & Unresolved: \code{T=42}, \code{N=9}, \code{M=47}, \code{Stage=50} \\
    SCLC$^\dagger$ & F2 & 43 & 43 & 43/43 & 43/43 & 43/43 & Unresolved: \code{T=28}, \code{N=23}, \code{M=34}, \code{Stage=42} \\
    Breast & F3 & 100 & 200 & 200/200 & 200/200 & 200/200 & \code{fragment}: T $41.5\%$, N $16.0\%$, M $80.0\%$; 3 \code{P10} near-misses \\
    Prostate & F3 & 100 & 200 & 200/200 & 200/200 & 200/200 & \code{fragment}: T $58.0\%$, N $38.5\%$, M $66.0\%$; 41 unconfirmed axes \\
    \midrule
    \textbf{Total} & \textbf{All} & \textbf{902} & \textbf{1{,}102} & \textbf{100.0\%} & \textbf{100.0\%} & \textbf{100.0\%} & \textbf{0 \strict{} diffs; 0/22 behavioral defects exposed} \\
    \bottomrule
  \end{tabularx}
  \vspace{0.2em}

  \raggedright\scriptsize{$^\dagger$For NSCLC and SCLC, Graph=Lean compares aligned IASLC/AJCC~9th Python rules (\code{legacy}) against compiled Lean rules (\code{lean\_registry}) inside Lean~2.0.2, avoiding the AJCC~8th SCLC edition drift in Original~1.4.36 (Table~\ref{tab:taxonomy}). On the $160$-case latency sample ($20$/cancer), all engines also agree $160/160$ ($100\%$).}
\end{table}

\paragraph{Paired Breast \& Prostate Gold Fidelity and Early-Prototype Regression ($400$ States / $1{,}200$ Axes).}
Zooming into the $400$ paired breast and prostate production states ($100$ \code{mixed\_20261117} + $100$ \code{v37\_20261203} nodes across \code{original\_136\_skill} and \code{lean\_202\_paired\_skill}; $251$ determinate single-value gold axes), Table~\ref{tab:bp-parity} highlights two critical findings. First, \medrust{} (\compat{} and \strict{}) matches Graph~1.4.36 and Lean~2.0.2 on $1{,}200/1{,}200$ axes across full code, \code{tier\_kind}, and \code{lower\_bound} (plus $28/28$ boundary probes, $224/224$ M-axis grid points, and $100/100$ prostate N-axis grid points), faithfully preserving both determinate gold benchmarks ($90.04\%$ and $91.24\%$). Second, full replay exposed a real migration bug in an earlier unverified Rust prototype (\code{tn}) that collapsed post-neoadjuvant \code{T0|Tis(DCIS)} (\code{finite\_range}) to single-value \code{T0} on two breast cases (\code{BRX\_0636504C0D40193E} and \code{BR\_B8F04327F652B374}) where pathology reported Miller--Payne grade~5 without explicitly excluding residual DCIS---a regression completely missed by both a $40$-case stratified sample ($80/80$) and single-value gold scoring.

\begin{table}[htbp]
  \centering
  \caption{Full paired replay parity across $400$ breast/prostate states ($1{,}200$ axis evaluations) and determinate gold accuracy ($251$ determinate axes).}
  \label{tab:bp-parity}
  \footnotesize
  \setlength{\tabcolsep}{4pt}
  \renewcommand{\arraystretch}{1.12}
  \resizebox{\textwidth}{!}{%
  \begin{tabular}{@{}l r r r r r l@{}}
    \toprule
    \textbf{Engine Comparison} & \textbf{States (/400)} & \textbf{T} & \textbf{N} & \textbf{M} & \textbf{Axes (/1200)} & \textbf{Tier / Bound Fidelity} \\
    \midrule
    Graph 1.4.36 vs.\ Lean 2.0.2 & 400 (100.0\%) & 400 & 400 & 400 & 1{,}200 & 1{,}200/1{,}200 (Stage 400/400) \\
    Graph/Lean vs.\ Early Rust Proto. & 398 (99.5\%) & \textbf{398} & 400 & 400 & 1{,}198 & Codes only (\textbf{2 ypT0 bugs}) \\
    Graph/Lean vs.\ \medrust{} (\compat{}) & \textbf{400 (100.0\%)} & \textbf{400} & \textbf{400} & \textbf{400} & \textbf{1{,}200} & \textbf{1{,}200/1{,}200} (code+tier+bound) \\
    \medrust{} (\strict{}) vs.\ (\compat{}) & \textbf{400 (100.0\%)} & \textbf{400} & \textbf{400} & \textbf{400} & \textbf{1{,}200} & \textbf{0 historical regressions} \\
    \midrule
    \multicolumn{7}{@{}l}{\textbf{Determinate-Axis Gold Accuracy ($n=251$):} All engines match identically---} \\
    \multicolumn{7}{@{}l}{\quad \code{original\_136\_skill}: T $84/94$, N $112/115$, M $30/42$ $\Rightarrow$ \textbf{226/251 (90.04\%)} (coarse-M: \textbf{230/251, 91.63\%}).} \\
    \multicolumn{7}{@{}l}{\quad \code{lean\_202\_paired\_skill}: T $85/94$, N $113/115$, M $31/42$ $\Rightarrow$ \textbf{229/251 (91.24\%)} (coarse-M: \textbf{233/251, 92.83\%}).} \\
    \bottomrule
  \end{tabular}}
\end{table}

\paragraph{Empirical Motivation: Imperfect Evidence and Natural LLM Drift Across $800$ Persisted States.}
To ground our decision-robustness formulation in real Stage~1 extraction behavior without invoking new LLM calls, we audited all \textbf{800 persisted breast and prostate extraction states} across six stored production runs ($200$ \code{mixed} + $600$ \code{v37} = $2{,}400$ axis evaluations; $0$ parse errors). Across all $2{,}400$ real axes, \textbf{57.8\% ($1{,}387/2{,}400$) represent imperfect, non-exact evidence}: $1{,}261$ \code{unknown} ($52.5\%$), $36$ \code{conflict} ($1.5\%$), $35$ \code{explicit\_not\_assessable} ($1.5\%$), $25$ \code{bounded} ($1.0\%$), $20$ \code{finite\_range} ($0.8\%$), and $10$ \code{coarse} ($0.4\%$), versus $1{,}013$ \code{exact} ($42.2\%$).

\begin{figure}[htbp]
  \centering
  \includegraphics[width=\textwidth]{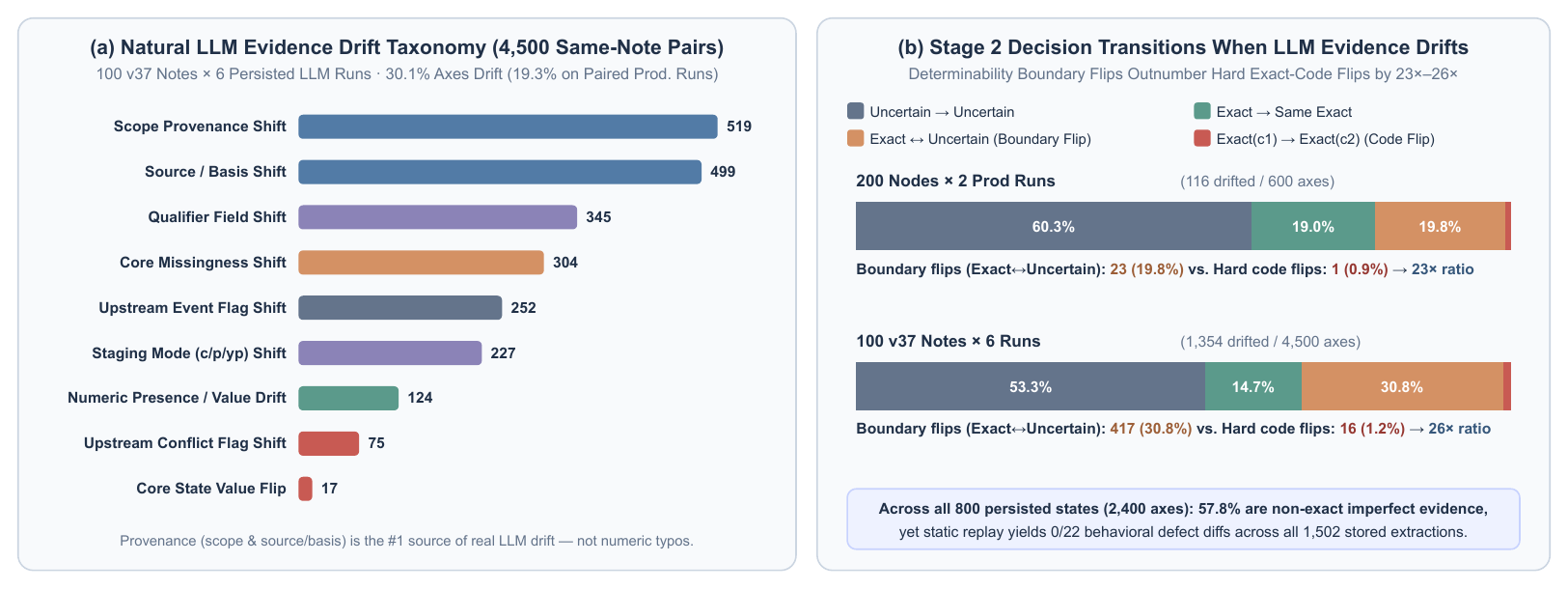}
  \caption{Natural LLM evidence drift across persisted production extractions ($800$ states / $2{,}400$ axes; zero new API calls). (a)~Provenance shifts (\code{scope} and \code{source/basis}) are the top drivers of same-note extraction drift across $4{,}500$ pairwise axes ($100$ \code{v37} notes $\times 6$ runs). (b)~When structured evidence drifts, determinability-boundary flips (\code{Exact} $\leftrightarrow$ \code{Uncertain}) outnumber hard exact-code flips by $23\times$--$26\times$.}
  \label{fig:drift}
\end{figure}

Comparing repeated LLM extractions of the \emph{exact same clinical note} reveals substantial natural evidence drift (Figure~\ref{fig:drift}):
\begin{itemize}[leftmargin=1.4em,itemsep=0.2em]
  \item \textbf{Pair Set A ($200$ nodes $\times 2$ identical-code production runs = $600$ paired axes):} Structured evidence differs ($z_A \neq z_B$) on \textbf{19.3\% ($116/600$)} of axes, led by \code{source\_or\_basis\_shift} ($46$), \code{scope\_provenance\_shift} ($35$), \code{qualifier\_field\_shift} ($32$), and \code{core\_missingness\_shift} ($24$), whereas numeric value drift occurs only once ($1$). On drifted axes, Stage~2 outcomes show \textbf{23 determinability-boundary flips (\code{Exact} $\leftrightarrow$ \code{Uncertain}, $19.8\%$)} versus only \textbf{1 hard exact-code flip ($0.9\%$, \code{pM1} $\leftrightarrow$ \code{cM1})}---a \textbf{23$\times$ ratio}. Across the $251$ determinate gold axes, $27$ drifted ($226$ both correct, $22$ both wrong, $3$ flips: $2$ exact-vs-abstain, $1$ wrong exact code).
  \item \textbf{Pair Set B ($100$ \code{v37} notes $\times \binom{6}{2}=15$ run pairs = $4{,}500$ paired axes):} Structured evidence drifts on \textbf{30.1\% ($1{,}354/4{,}500$)} of axes, again dominated by \code{scope\_provenance\_shift} ($519$) and \code{source\_or\_basis\_shift} ($499$) ahead of qualifiers ($345$), core missingness ($304$), upstream event flags ($252$), and mode shifts ($227$). When drifted, \textbf{417 axes ($30.8\%$)} cross the \code{Exact} $\leftrightarrow$ \code{Uncertain} boundary versus only \textbf{16 ($1.2\%$)} flipping between two distinct exact codes (\code{T4b} $\leftrightarrow$ \code{T2}, \code{N1a} $\leftrightarrow$ \code{N2a})---a \textbf{26$\times$ ratio}.
\end{itemize}
In real clinical extraction, \emph{provenance instability}---not numerical typos---is the dominant driver of Stage~1 drift, and its primary effect is pushing records across the determinability boundary where Stage~2's evidence-contract gates operate.

\subsection{RQ2: Two-Sided Paired Decision Robustness Stress Test (3,555 Pairs)}
\label{sec:rq2}

Because static historical replay leaves most evidence-change paths unexercised, we constructed a real-anchored paired stress test directly instantiating $C(z, z') \implies Q(f(z), f(z'))$ across all eight cancers. Starting from all $1{,}102$ real clinical states, we applied our six operator families (\code{OP1}--\code{OP6}; Table~\ref{tab:operators}) wherever the real anchor satisfied the clinical context $C$, generating \textbf{3,555 real-anchored clinical $(z, z')$ pairs} ($1{,}506$ breast/prostate + $2{,}049$ GI/pancreatic/lung): $2{,}111$ under-commitment/preservation pairs (\code{OP1}--\code{OP3}) and $1{,}444$ over-commitment/abstention-and-conflict pairs (\code{OP4}--\code{OP6}). We evaluated four engines: two trivial decision policies (\emph{Always-Same} and \emph{Always-Abstain}), the deployed production rules (\compat{}, bit-exact with Graph~1.4.36 and Lean~2.0.2), and \medrust{} (\strict{}).

\begin{table}[htbp]
  \centering
  \caption{Two-sided decision robustness across $n=3{,}555$ real-anchored clinical evidence pairs $(z, z')$ spanning all eight cancers ($1{,}102$ real anchor states, elapsed $0.96\,\text{s}$). Deployed rules already pass $100\%$ of core-evidence removal (\code{OP4}) yet fail $35.6\%$ ($1{,}079/3{,}034$) of populated-field obligations (\code{OP1}--\code{OP3}, \code{OP5}--\code{OP6}).}
  \label{tab:two-sided-robustness}
  \scriptsize
  \setlength{\tabcolsep}{3.5pt}
  \renewcommand{\arraystretch}{1.14}
  \resizebox{\textwidth}{!}{%
  \begin{tabular}{@{}l c r r r r r@{}}
    \toprule
    \textbf{Engine / Operator Slice} & \textbf{Side} & \textbf{Pairs ($n$)} & \textbf{Always-Same} & \textbf{Always-Abstain} & \textbf{Deployed (\compat{})} & \textbf{\medrust{} (\strict{})} \\
    \midrule
    \code{OP1} Strengthening (numeric $\uparrow$) & Under & 841 & 841 (100.0\%) & 0 (0.0\%) & 805 (95.7\%) & \textbf{841 (100.0\%)} \\
    \code{OP2} Dominance \& Stage Compl. & Under & 447 & 91 (20.4\%) & 0 (0.0\%) & 326 (72.9\%) & \textbf{447 (100.0\%)} \\
    \code{OP3} Non-Interference & Under & 823 & 823 (100.0\%) & 0 (0.0\%) & 724 (88.0\%) & \textbf{823 (100.0\%)} \\
    \midrule
    \code{OP4} Core Evidence Removal & Over & 521 & 0 (0.0\%) & 518 (99.4\%) & \textbf{521 (100.0\%)} & \textbf{521 (100.0\%)} \\
    \code{OP5} Provenance Degradation & Over & 199 & 0 (0.0\%) & 199 (100.0\%) & \textbf{8 (4.0\%)} & \textbf{199 (100.0\%)} \\
    \code{OP6} Contradiction / Corrupt Val. & Over & 724 & 0 (0.0\%) & 191 (26.4\%) & \textbf{92 (12.7\%)} & \textbf{724 (100.0\%)} \\
    \midrule
    Preservation Subtotal (\code{OP1}--\code{OP3}) & Under & 2{,}111 & 1{,}755 (83.1\%) & 0 (0.0\%) & 1{,}855 (87.9\%) & \textbf{2{,}111 (100.0\%)} \\
    Abstention/Conflict Subtotal (\code{OP4}--\code{OP6}) & Over & 1{,}444 & 0 (0.0\%) & 908 (62.9\%) & 621 (43.0\%) & \textbf{1{,}444 (100.0\%)} \\
    Populated-Field Subtotal (excl.\ \code{OP4}) & Both & 3{,}034 & 1{,}755 (57.8\%) & 390 (12.9\%) & \textbf{1{,}955 (64.4\%)} & \textbf{3{,}034 (100.0\%)} \\
    \textbf{All Pairs Combined (\code{OP1}--\code{OP6})} & \textbf{Both} & \textbf{3{,}555} & \textbf{1{,}755 (49.4\%)} & \textbf{908 (25.5\%)} & \textbf{2{,}476 (69.6\%)} & \textbf{3{,}555 (100.0\%)} \\
    \bottomrule
  \end{tabular}}
\end{table}

\begin{figure}[htbp]
  \centering
  \includegraphics[width=\textwidth]{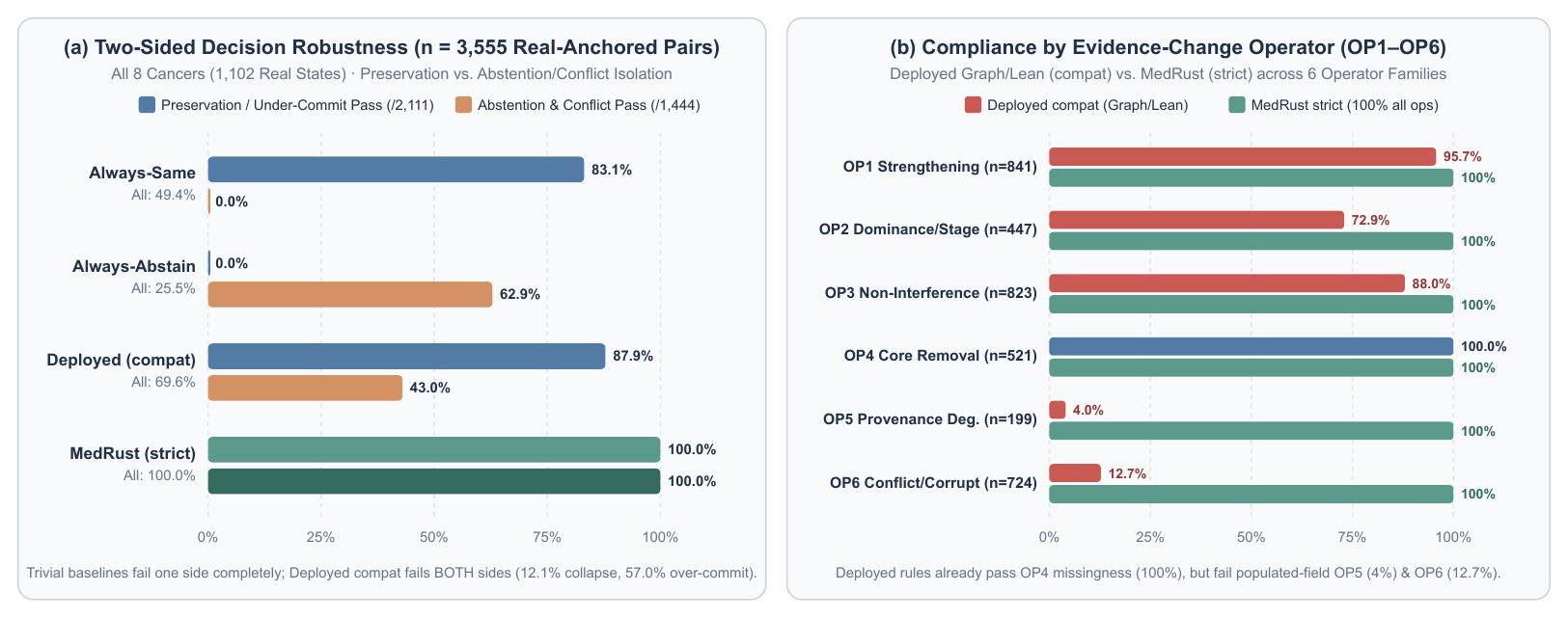}
  \caption{Two-sided decision robustness on $3{,}555$ real-anchored clinical evidence pairs across all eight cancers. (a)~Trivial baselines collapse completely on one side (\emph{Always-Same} fails $100\%$ of abstention/conflict obligations; \emph{Always-Abstain} fails $100\%$ of preservation obligations and $37.1\%$ of abstention/conflict obligations requiring explicit \code{Conflict} or \code{FiniteRange}), while deployed rules fail both sides ($12.1\%$ collapse, $57.0\%$ over-commitment). (b)~Per-operator compliance validates our central distinction from \medlean{}: deployed rules already pass $100\%$ of core-evidence removal (\code{OP4}), while collapsing on populated-field provenance degradation (\code{OP5}, $4.0\%$) and contradiction/corruption (\code{OP6}, $12.7\%$).}
  \label{fig:two-sided}
\end{figure}

Table~\ref{tab:two-sided-robustness} and Figure~\ref{fig:two-sided} establish three core findings:
\begin{enumerate}[leftmargin=1.4em,itemsep=0.2em]
  \item \textbf{Trivial baselines fail fundamentally on opposite sides.} \emph{Always-Same} violates $100.0\%$ ($1{,}444/1{,}444$) of over-commitment obligations and $16.9\%$ of under-commitment pairs requiring stage escalation (\code{OP2}: \code{M1} or \code{N3c} dominance), scoring $49.4\%$ overall. Conversely, \emph{Always-Abstain} fails $100.0\%$ ($2{,}111/2{,}111$) of preservation obligations and still fails $37.1\%$ ($536/1{,}444$) of over-commitment pairs---because $533$ contradiction pairs require explicit \code{Conflict} isolation rather than silent \code{Unknown}, and $3$ post-neoadjuvant DCIS widening pairs require exact \code{FiniteRange(T0|Tis(DCIS))}.
  \item \textbf{Empirical confirmation of our distinction from \medlean{}.} Deployed staging rules (\compat{}) already achieve \textbf{521/521 (100.0\%)} on \code{OP4} (core evidence removal), proving that pure missing-as-negative leakage has already been engineered out of the production tables. By contrast, \textbf{100\% of deployed failures ($1{,}079/3{,}034 = 35.6\%$)} strike populated-field obligations: \code{OP5} provenance degradation passes only \textbf{8/199 (4.0\%)} (only prostate \code{M} fragments pass; \code{P10}--\code{P13} fail $191$ pairs), \code{OP6} contradiction/corruption passes only \textbf{92/724 (12.7\%)} (only breast \code{T} zero-size passes), \code{OP2} passes $72.9\%$ ($121$ failures across \code{P01}, \code{GI-03}, \code{NL-D2}), \code{OP3} passes $88.0\%$ ($99$ \code{P09} failures), and \code{OP1} passes $95.7\%$ ($36$ \code{P02} failures).
  \item \textbf{Concrete downstream AJCC Stage corruption eliminated by \strict{}.} While gastric ($572/572$) and colorectal ($690/690$) already pass $100\%$ of pairs, deployed \compat{} fails on breast ($529/1{,}092 = 48.4\%$), prostate ($208/414 = 50.2\%$), pancreatic ($183/388 = 47.2\%$), NSCLC ($25/82 = 30.5\%$), SCLC ($20/39 = 51.3\%$), and esophageal ($249/278 = 89.6\%$). Downstream, these axis-level bugs induce \textbf{77 dropped valid AJCC stages} ($29$ esophageal \code{GI-03} + $48$ NSCLC \code{NL-D2}) and \textbf{114 strictly fabricated AJCC stages} on unstageable corrupted cases ($82$ pancreatic \code{PA-D2} Stage~IV, $20$ \code{PA-D1} IA/IIB, $10$ \code{PA-D3} IA/IB/IIB, and $2$ SCLC \code{SC-D1/D3} Stage~IVA; an additional $93$ pancreatic \code{PA-D1}/\code{PA-D3} cases fabricate a corrupted T category while overall Stage~IV remains independently determined by \code{M1}). \medrust{} (\strict{}) resolves all $3{,}555/3{,}555$ ($100.0\%$) pairs with zero violations.
\end{enumerate}

\subsection{RQ3: Production Defect Audit (22 Distinct Root-Cause Defects Across 24 Probes)}
\label{sec:rq3}

Translating all eight cancers into formal specifications and checking the deployed \compat{} models against our single-input and relational invariants exposed \textbf{22 distinct root-cause production defects} present in both Graph~1.4.36 and Lean~2.0.2, reproduced across $24$ boundary probes: $13$ distinct defects in breast/prostate (Table~\ref{tab:defects-bp}) and $9$ distinct root-cause defects reproduced via $11$ live probes directly against the deployed \code{tnm-lean} binary in esophageal, pancreatic, NSCLC, and SCLC (Table~\ref{tab:defects-gi-lung}). Across all $22$ defects, $13$ violate single-input obligations and $9$ violate relational obligations; $17$ cause over-commitment and $5$ cause under-commitment/collapse.

\begin{table}[htbp]
  \centering
  \caption{Part~A: Thirteen distinct real production defects (\code{P01}--\code{P13}) discovered in deployed Breast and Prostate \code{compact\_r5} rule tables (Graph~1.4.36 and Lean~2.0.2). Historical replay across all $1{,}102$ states caught \textbf{0/13}.}
  \label{tab:defects-bp}
  \scriptsize
  \setlength{\tabcolsep}{2.8pt}
  \renewcommand{\arraystretch}{1.14}
  \begin{tabularx}{\textwidth}{@{}l l l >{\hsize=1.18\hsize\raggedright\arraybackslash}X >{\hsize=0.82\hsize\raggedright\arraybackslash}X@{}}
    \toprule
    \textbf{ID} & \textbf{Axis} & \textbf{Op / Side} & \textbf{Deployed Graph / Lean Behavior} & \textbf{\medrust{} \strict{} Contract (Thm.)} \\
    \midrule
    \code{P01} & Breast N & \code{OP2} / Under & Supraclavicular (\code{N3c}) + infraclavicular (\code{N3a}) tie at priority $5600$ $\to$ \code{conflicting\_rules} blank & \code{N3c} strictly dominates \code{N3a} (\code{R03}) \\
    \code{P02} & Breast N & \code{OP1} / Under & $p/yp$ IM + axillary macro capped at $\le 9$; \code{pos\_count} $9 \to 10$ drops \code{N3b} to unresolved \code{bounded N1} & Maintains \code{N3b} for all counts $\ge 10$ (\code{R02}) \\
    \code{P03} & Breast N & \code{OP6} / Over & \code{node\_state=negative} + \code{pos\_count=3} $\to$ emits \code{N0} & Rejects to \code{Conflict} (\code{R09}) \\
    \code{P04} & Breast N & \code{OP6} / Over & \code{node\_state=positive} + \code{deposit\_kind=itc} $\to$ emits \code{N1mi|N1a} & Rejects to \code{Conflict} (\code{R09}) \\
    \code{P05} & Breast N & \code{OP6} / Over & \code{positive} + axillary + \code{pos\_count=0} + \code{micro} $\to$ \code{N1mi} & Rejects to \code{Conflict} (\code{R09}) \\
    \code{P06} & Breast N & \code{OP6} / Over & \code{node\_state=itc\_only} + \code{max\_deposit\_mm=5.0} $\to$ \code{N0(i+)} & Rejects to \code{Conflict} (\code{R09}) \\
    \code{P07} & Breast T & \code{OP6} / Over & \code{dcis\_only} / \code{paget\_only} / \code{no\_primary} + \code{size\_mm=25} $\to$ \code{Tis}/\code{T0} & Rejects to \code{Conflict} (\code{R09}) \\
    \code{P08} & Prost.\ T & \code{OP6} / Over & Incidental resection with $0.0\%$ tumor satisfies $\le 5$ $\to$ \code{T1a} & Requires $> 0\%$; $0\%$ emits no code (\code{R10}) \\
    \code{P09} & Prost.\ T & \code{OP3} / Under & \code{T1a}/\code{T1b} omit \code{local\_extent=uncertain} (unlike \code{T1c}) & Aligns \code{T1a}/\code{T1b} with \code{T1c} (\code{R04}) \\
    \code{P10} & Breast T & \code{OP5} / Over & $p/yp$ \code{size\_based} lacks \code{source=resection} guard in rule table & Enforces \code{source=resection} (\code{R05}) \\
    \code{P11} & Breast T & \code{OP5} / Over & \code{T0}/\code{Tis(DCIS)}/\code{Tis(Paget)} fire on \code{scope=fragment} & Requires full report scope (\code{R06}) \\
    \code{P12} & Breast N & \code{OP5} / Over & \code{pN0(i+)}/\code{ypN0(i+)} fire on \code{scope=fragment} & Requires full report scope (\code{R06}) \\
    \code{P13} & Distant M & \code{OP5} / Over & \code{M0}/\code{cM0} omit \code{basis=clinical} guard in rule table & Enforces \code{basis=clinical} (\code{R07}) \\
    \bottomrule
  \end{tabularx}
\end{table}

\begin{table}[htbp]
  \centering
  \caption{Nine additional distinct root-cause boundary defects across Esophageal, Pancreatic, NSCLC, and SCLC, reproduced across $11/11$ live probes directly on the deployed \code{tnm-lean} binary (Lean~2.0.2). (\code{GI-03-a/b} exercise two stage rows of the same omitted \code{"T0"} defect; \code{PA-D1-zero/neg} exercise zero and negative inputs on the same missing $>0$ guard.)}
  \label{tab:defects-gi-lung}
  \scriptsize
  \setlength{\tabcolsep}{2.8pt}
  \renewcommand{\arraystretch}{1.14}
  \begin{tabularx}{\textwidth}{@{}l l l >{\hsize=0.90\hsize\raggedright\arraybackslash}X >{\hsize=1.10\hsize\raggedright\arraybackslash}X@{}}
    \toprule
    \textbf{Probe ID} & \textbf{Cancer} & \textbf{Op / Side} & \textbf{Live Lean / \compat{} Output} & \textbf{\strict{} Output \& Root Cause (Thm.)} \\
    \midrule
    \code{GI-03-a} & Esoph. & \code{OP2} / Under & \code{ypT0 N1 M0} $\to$ \code{stage=None} & \code{Stage IIIA}; edge comment cites \code{T0-2} but omits \code{"T0"} (\code{R14}) \\
    \code{GI-03-b} & Esoph. & \code{OP2} / Under & \code{ypT0 N2 M0} $\to$ \code{stage=None} & \code{Stage IIIB}; \code{"T0"} missing from \code{when.T} \& \code{T.domain} (\code{R14}) \\
    \code{PA-D1-zero} & Panc. & \code{OP6} / Over & \code{size\_cm=0.0} $\to$ \code{T1a (IA)} & \code{T=CONFLICT}; \code{TERM\_T1a} only checks \code{<= 0.5} (\code{R17}) \\
    \code{PA-D1-neg} & Panc. & \code{OP6} / Over & \code{size\_cm=-1.5} $\to$ \code{T1a (IA)} & \code{T=CONFLICT}; negative diameter passes \code{<= 0.5} (\code{R17}) \\
    \code{PA-D2-M} & Panc. & \code{OP6} / Over & \code{no\_distant\_mets} + \code{present} $\to$ \code{M1 (IV)} & \code{M=CONFLICT}; edge ordering silently absorbs negation (\code{R17}) \\
    \code{PA-D3-T} & Panc. & \code{OP6} / Over & \code{no\_primary} + \code{size\_cm=3.0} $\to$ \code{T2 (IB)} & \code{T=CONFLICT}; no positive/negative mutual exclusion (\code{R17}) \\
    \code{NL-D1-zero} & NSCLC & \code{OP6} / Over & \code{size\_cm=0.0} $\to$ \code{T1a (IA1)} & \code{T=CONFLICT}; \code{nsclc/rules\_t.py:62} checks \code{<= 1.0} (\code{R19}) \\
    \code{NL-D2-T2a} & NSCLC & \code{OP2} / Under & Visceral pleura, \code{size=None} $\to$ \code{T=None} & \code{T2a (IB)}; \code{rules\_t.py:100} requires \code{size} (unlike SCLC, \code{R18}) \\
    \code{NL-D3-M} & NSCLC & \code{OP6} / Over & \code{no\_distant\_mets} + \code{M1b} $\to$ \code{M1b (IVA)} & \code{M=CONFLICT}; registry \code{max(hits)} ignores negative flag (\code{R19}) \\
    \code{SC-D1-zero} & SCLC & \code{OP6} / Over & \code{size\_cm=0.0} $\to$ \code{T1a (IA1)} & \code{T=CONFLICT}; \code{sclc/rules\_t.py:60} checks \code{<= 1.0} (\code{R21}) \\
    \code{SC-D3-M} & SCLC & \code{OP6} / Over & \code{no\_distant\_mets} + \code{M1a} $\to$ \code{M1a (IVA)} & \code{M=CONFLICT}; same registry \code{max(hits)} silent override (\code{R21}) \\
    \bottomrule
  \end{tabularx}
\end{table}

Two defects merit particular clinical attention because they represent severe logic errors even on clean, valid clinical inputs:
\begin{itemize}[leftmargin=1.4em,itemsep=0.2em]
  \item \textbf{Breast N Non-Monotonic Collapse (\code{P02}).} In the deployed \code{compact\_r5} rule table, pathological/post-neoadjuvant rules combining internal mammary involvement with axillary macrometastases explicitly bound \code{pos\_axillary\_count <= 9} (emitting \code{N3b}), while the \code{>= 10} rule (\code{N3a}) matches axillary-only involvement. Increasing positive axillary nodes from $9$ to $10$ causes the deployed engine to \emph{drop} from \code{N3b} to unresolved \code{bounded N1} (note that six real breast states already exhibit $\ge 10$ positive axillary nodes, up to $17$).
  \item \textbf{Esophageal \code{ypT0} Comment--Code Divergence (\code{GI-03-a/b}).} In esophageal's \code{graph.json}, the human-readable comments on the \code{STAGE\_YP} edges explicitly state \code{"T0-2 N1 M0 => IIIA"} and \code{"T0-3 N2 M0 => IIIB"}, yet \code{"T0"} was omitted from both \code{when.T} arrays and the stage T-domain list (\code{variables.T.domain}), causing post-neoadjuvant complete primary responders with residual nodal disease to receive \code{stage=None}.
\end{itemize}

Beyond these $22$ distinct defects, our structural audit also documented three schema/version gaps for clinical governance review: (1)~\code{gastric/graph.json} omits \code{T0 N1..N3} and \code{Tis N0} from \code{STAGE\_YP} and \code{Nplus} from \code{STAGE\_P/YP}; (2)~\code{colorectal/graph.json} lacks a pathological \code{T0} node (preventing \code{ypT0} expression); and (3)~prostate's schema declares \code{no\_primary} under \code{core\_primary\_state} without a corresponding \code{T0} rule in \code{compact\_r5}.

\subsection{RQ4: Verification Methodology Across All 22 Production Defects and 16 Synchronous Mutations}
\label{sec:rq4}

A common pitfall when benchmarking formal verification against software testing is \emph{circular verification}: mutating an implementation while leaving a verbatim reference specification intact, turning verification into a trivial equality check. To eliminate circularity and evaluate \emph{every} cancer in our eight-cancer suite, we benchmarked verification methodologies across \textbf{38 defects}:
\begin{itemize}[leftmargin=1.4em,itemsep=0.15em]
  \item \textbf{All 22 Real Production Defects (8 Cancers: \code{P01}--\code{P13} + \code{GI-03}, \code{PA-D1--D3}, \code{NL-D1--D3}, \code{SC-D1/D3}).} Evaluated directly on the unmodified deployed \compat{} model across five random seeds (\code{20261221}--\code{20261225}) over continuous $10^{-6}$-precision numeric domains up to $50{,}000$ samples per module ($400{,}000$ evaluations/seed; $2\times 10^6$ total per method).
  \item \textbf{16 Non-Tautological Synchronous Mutations (\code{M01}--\code{M16}, Appendix~\ref{app:mutations}).} Each mutation synchronously alters \emph{both} \code{spec\_*\_strict} and \code{classify\_*\_strict} so that \code{exec == spec} remains vacuously true; Verus can catch a mutation \emph{only} if an independent clinical invariant fails.
\end{itemize}
Crucially, to test our paper's distinction between single-input and relational checks without assuming a reference oracle, we also evaluate \textbf{oracle-free black-box invariant checkers} directly on \compat{} (verified to incur \textbf{0 false positives} on clean \strict{}): single-input invariants alone ($50\text{k}$ random inputs per module) versus paired relational invariants $C(z, z') \implies Q(f(z), f(z'))$ alone ($50\text{k}$ pairs per module).

\begin{table}[htbp]
  \centering
  \caption{All-8-cancer verification benchmark across all $22$ distinct real production defects (5-seed continuous $10^{-6}$ domain) and $16$ synchronous non-tautological mutations (\code{M01}--\code{M16}). All methods achieve $0$ false positives (FP) on the clean \strict{} baseline.}
  \label{tab:all22-verification}
  \scriptsize
  \setlength{\tabcolsep}{3.4pt}
  \renewcommand{\arraystretch}{1.14}
  \resizebox{\textwidth}{!}{%
  \begin{tabular}{@{}l r r r r r r r@{}}
    \toprule
    \textbf{Verification Method} & \textbf{Real (/22)} & \textbf{Single (/13)} & \textbf{Relat.\ (/9)} & \textbf{Over (/17)} & \textbf{Under (/5)} & \textbf{Muts (/16)$^\dagger$} & \textbf{Clean FP / Time} \\
    \midrule
    Historical Replay ($1{,}102$ states) & 0.0 (0.0\%) & 0.0 & 0.0 & 0.0 & 0.0 & 3 (18.8\%) & 0 / 15.6\,s \\
    Oracle-Free Single-Input ($50\text{k}$/mod) & 10 (45.5\%) & 9 & 1 & 9 & 1 & --- & \textbf{0} / 7.4\,s \\
    Oracle-Free Relational ($50\text{k}$ pairs/mod) & 9 (40.9\%) & 0 & 9 & 4 & 5 & --- & \textbf{0} / 7.4\,s \\
    Coarse Finite Grid ($187{,}771$ pts, 8 mods) & 16 (72.7\%) & 8 & 8 & 12 & 4 & 10 (62.5\%) & 0 / 3.0\,s \\
    Random Testing ($100$/mod, 5 seeds) & 14.2 (64.5\%) & 8.2 & 6.0 & 11.8 & 2.4 & --- & 0 / 0.02\,s \\
    Random Testing ($1\text{k}$/mod, 5 seeds) & 17.6 (80.0\%) & 8.8 & 8.8 & 12.8 & 4.8 & 9 (56.2\%) & 0 / 0.18\,s \\
    Random Testing ($50\text{k}$/mod, 5 seeds) & 18.0 (81.8\%) & 9.0 & 9.0 & 13.0 & 5.0 & 12 (75.0\%) & 0 / 9.02\,s \\
    Metamorphic Fuzz ($50\text{k}$ pairs/mod, 5 seeds) & 18.0 (81.8\%) & 9.0 & 9.0 & 13.0 & 5.0 & --- & 0 / 10.31\,s \\
    Combined Oracle-Free (Single + Relational) & 18 (81.8\%) & 9 & 9 & 13 & 5 & --- & \textbf{0} / 14.8\,s \\
    \midrule
    \textbf{Verus Formal Proof (267 VCs, \code{R01--R22})} & \textbf{22 (100.0\%)} & \textbf{13} & \textbf{9} & \textbf{17} & \textbf{5} & \textbf{16 (100.0\%)} & \textbf{0 / 3.08\,s$^\star$} \\
    \bottomrule
  \end{tabular}}
  \vspace{0.2em}

  \raggedright\scriptsize{$^\dagger$Part~B synchronous mutations (\code{M01}--\code{M16}; Appendix~\ref{app:mutations}) are defined on Breast/Prostate rules and evaluated under identical replay ($400$ states), random ($1\text{k}$/$50\text{k}$ per axis), coarse grid ($185{,}252$ pts), and live Verus checks (combined BP+GI/Lung Verus total: \textbf{38/38 = 100.0\%}). $^\star$Full clean proof suite verifies all $267$ VCs in $3.08\,\text{s}$; individual defect probes fail in $1.01$--$1.31\,\text{s}$ each.}
\end{table}

\begin{figure}[htbp]
  \centering
  \includegraphics[width=\textwidth]{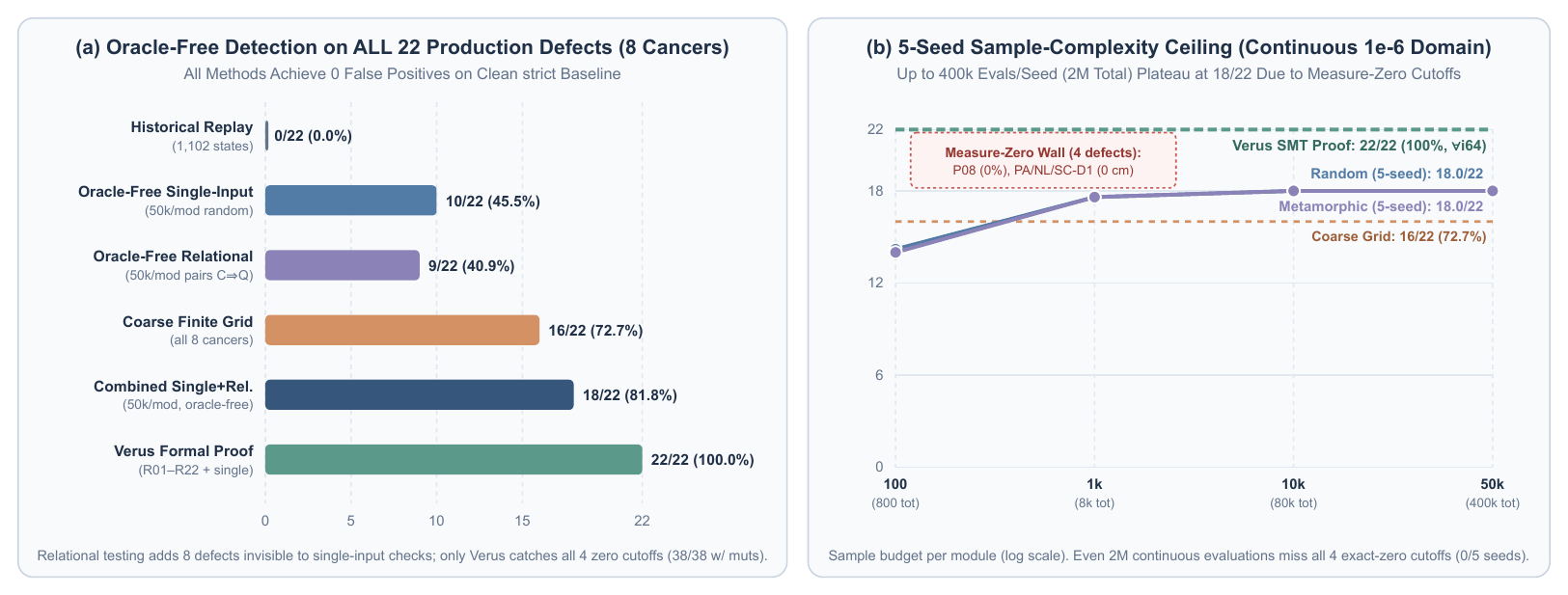}
  \caption{All-8-cancer verification landscape across all $22$ distinct production defects ($0$ FP on clean \strict{}). (a)~Oracle-free complementarity: single-input invariants catch $10/22$ defects while paired relational invariants $C \implies Q$ catch $9/22$, including $8$ defects invisible to single-input checks (\code{GI-03}, \code{NL-D2}, \code{P02}, \code{P09}--\code{P13}). (b)~Five-seed sample-complexity curves ($100$ to $50\text{k}$/module, continuous $10^{-6}$ domain): both random testing and paired metamorphic fuzzing plateau flat at $18.0/22$ ($0/5$ seeds detect the four measure-zero $\le 0$ cutoffs), whereas Verus SMT proves $22/22$ ($100\%$).}
  \label{fig:benchmark}
\end{figure}

Table~\ref{tab:all22-verification} and Figure~\ref{fig:benchmark} reveal four decisive structural properties of verification under imperfect evidence:
\begin{itemize}[leftmargin=1.4em,itemsep=0.2em]
  \item \textbf{Historical replay fails structurally ($0/22$ real defects across $1{,}102$ states; $3/16$ mutations).} Across $400$ historical breast/prostate states, $49/89$ ($55.1\%$) of deployed \code{compact\_r5} rules ($25/38$ in breast N, including every \code{N3a/N3b/N3c} $yp$ rule, and $13/20$ in prostate T) never fired once, rendering static replay blind to both rare valid combinations (\code{P01}, \code{P02}, \code{GI-03}) and malformed LLM edge cases.
  \item \textbf{Strict complementarity of single-input and relational checks without an oracle.} Without a reference oracle, single-input invariants detect $10/22$ defects (\code{P01}, \code{P03}--\code{P07}, \code{PA-D2/D3}, \code{NL-D3}, \code{SC-D3}), while paired relational checks $C(z, z') \implies Q(f(z), f(z'))$ detect $9/22$ (\code{P01}, \code{P02}, \code{P09}--\code{P13}, \code{GI-03}, \code{NL-D2})---\textbf{8 of which are completely invisible to single-input checks} (\code{P01} overlaps). Combining both raises oracle-free detection to $18/22$ ($81.8\%$) at $0$ FP.
  \item \textbf{The measure-zero continuous wall ($18.0/22$ plateau at $2\times 10^6$ evaluations).} Both five-seed random testing~\citep{claessen2000quickcheck} and paired metamorphic fuzzing saturate flat at $18.0/22$ from $10\text{k}$ to $50\text{k}$ samples per module ($400\text{k}$/seed, $2\text{M}$ total): on $0/5$ seeds do they hit the four measure-zero $\le 0$ cutoffs (\code{P08} at $0.0\%$; \code{PA-D1}, \code{NL-D1}, \code{SC-D1} at $0.0\,\text{cm}$), and likewise on Part~B $50\text{k}$ random misses all four exact continuous mutations (\code{M01} $0.0\,\text{mm}$, \code{M02} $5.5\,\text{mm}$, \code{M04} $2.0\,\text{mm}$, \code{M06} $5.0\%$). Coarse finite grids ($187{,}771$ pruned states out of $1.71\times 10^6$ unfactored combinations; Appendix~\ref{app:grid}) additionally miss \code{P05} and \code{GI-03} ($16/22$).
  \item \textbf{Verus breaks the ceiling to $38/38$ ($100.0\%$) with $0$ FP.} Because Z3 reasons symbolically over all \code{i64} values simultaneously, Verus proves all $267$ VCs across eight cancers in $3.08\,\text{s}$ and catches $22/22$ production defects ($1.01$--$1.28\,\text{s}$ each) plus $16/16$ synchronous mutations ($1.20$--$1.31\,\text{s}$ each)---faster than a single seed of $50\text{k}$ random ($9.02\,\text{s}$) or metamorphic fuzzing ($10.31\,\text{s}$).
\end{itemize}

\subsection{RQ5: Runtime Efficiency and End-to-End Bottleneck Analysis}
\label{sec:rq5}

\begin{figure}[htbp]
  \centering
  \includegraphics[width=\textwidth]{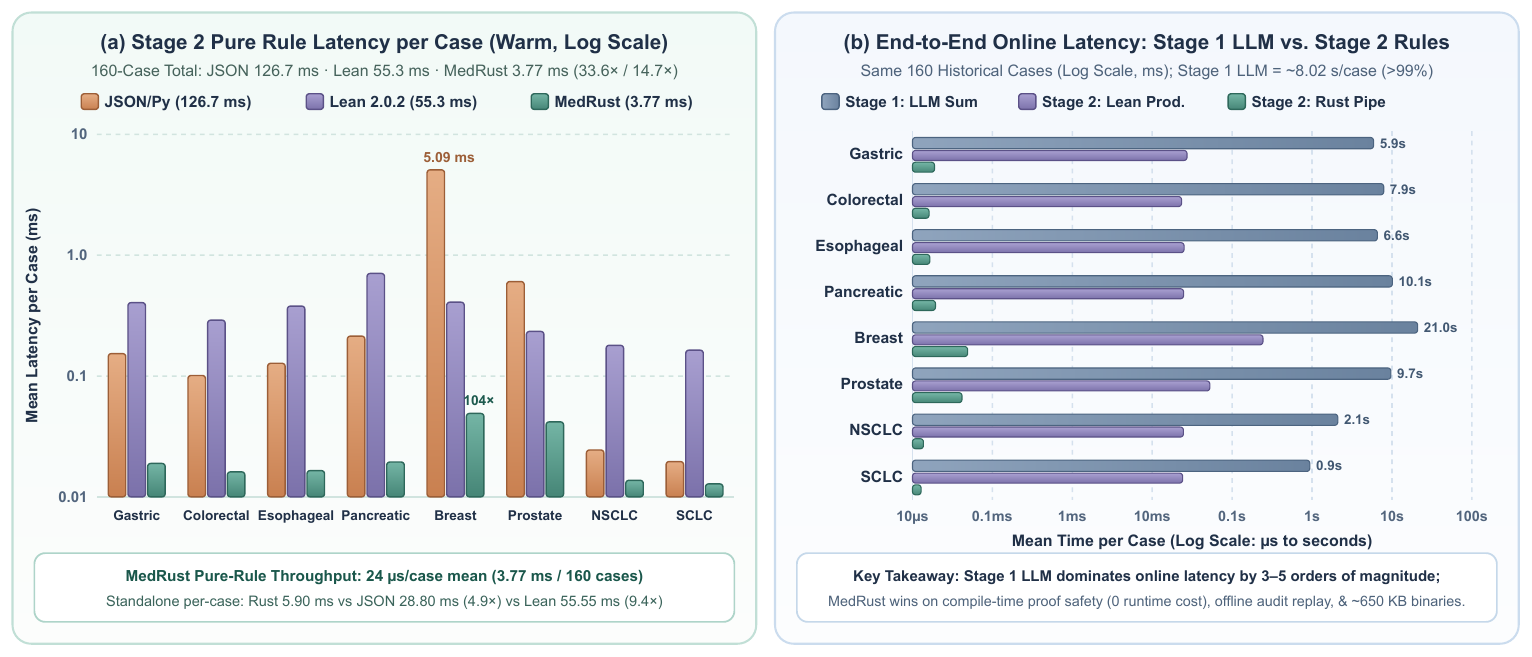}
  \caption{(a)~Stage~2 warm pure-rule latency per case across all eight cancers (log scale, ms), highlighting \medrust{}'s $33.6\times$ overall speedup over Python/JSON ($104\times$ on breast \code{compact\_r5}) and $14.7\times$ speedup over persistent Lean~2.0.2. (b)~End-to-end latency decomposition across the same $160$ cases (log scale, $\mu\text{s}$ to seconds): Stage~1 LLM extraction dominates online latency by $3$--$5$ orders of magnitude.}
  \label{fig:efficiency}
\end{figure}

To separate pure rule-evaluation throughput from process-launch overhead and Stage~1 LLM extraction latency, we benchmarked Original JSON/Python, Lean~2.0.2, and \medrust{} across a deterministically sampled $160$-case eight-cancer cohort ($20$/cancer, SHA-256 sorted by \code{case\_id} with fixed seed \code{MedRust-MultiCancer-20261217:}; $160/160$ parity) inside \code{benchmark\_efficiency.py} under both warm pure-rule and production standalone regimes, and compiled Stage~1 LLM extraction latencies directly from the historical execution logs of those identical $160$ cases (Table~\ref{tab:efficiency} and Figure~\ref{fig:efficiency}).

\begin{table}[htbp]
  \centering
  \caption{Latency comparison across the same $160$ cases ($20$/cancer, Apple Silicon, reproducible via \code{benchmark\_efficiency.py}): Stage~2 warm pure-rule evaluation, Stage~2 production standalone per-case invocation, and historical Stage~1 LLM extraction latency.}
  \label{tab:efficiency}
  \scriptsize
  \setlength{\tabcolsep}{3.5pt}
  \renewcommand{\arraystretch}{1.14}
  \resizebox{\textwidth}{!}{%
  \begin{tabular}{@{}l r r r r r r r r@{}}
    \toprule
    & \multicolumn{3}{c}{\textbf{Stage 2: Warm Pure Rules (ms/case)}} & \multicolumn{3}{c}{\textbf{Stage 2: Standalone (ms/case)}} & \multicolumn{2}{c}{\textbf{Stage 1: LLM Logs}} \\
    \cmidrule(lr){2-4} \cmidrule(lr){5-7} \cmidrule(lr){8-9}
    \textbf{Cancer} & \textbf{JSON/Py} & \textbf{Lean} & \textbf{\medrust{}} & \textbf{JSON/Py} & \textbf{Lean} & \textbf{Rust} & \textbf{Calls} & \textbf{Mean (Med.)} \\
    \midrule
    Gastric & 0.153 & 0.405 & \textbf{0.019} & 1.74 & 27.29 & 11.79 & 6.0 & 5.88\,s (5.89\,s) \\
    Colorectal & 0.101 & 0.290 & \textbf{0.016} & 3.29 & 23.33 & 3.82 & 7.2 & 7.90\,s (7.65\,s) \\
    Esophageal & 0.128 & 0.379 & \textbf{0.017} & 1.08 & 24.97 & 5.03 & 6.0 & 6.57\,s (6.19\,s) \\
    Pancreatic & 0.214 & 0.707 & \textbf{0.019} & 1.45 & 24.64 & 4.07 & 1.0 & 10.10\,s (7.49\,s) \\
    Breast & 5.087 & 0.408 & \textbf{0.049} & 200.12 & 242.90 & 6.98 & 5.0 & 20.98\,s (16.12\,s) \\
    Prostate & 0.606 & 0.234 & \textbf{0.042} & 21.88 & 52.58 & 5.44 & 3.9 & 9.70\,s (9.00\,s) \\
    NSCLC & 0.024 & 0.180 & \textbf{0.014} & 0.44 & 24.62 & 5.26 & 1.0 & 2.10\,s (0.79\,s) \\
    SCLC & 0.020 & 0.164 & \textbf{0.013} & 0.40 & 24.06 & 4.80 & 1.0 & 0.94\,s (0.79\,s) \\
    \midrule
    \textbf{160-Case Total} & \textbf{126.65\,ms} & \textbf{55.34\,ms} & \textbf{3.77\,ms}$^\star$ & \textbf{4{,}608.3\,ms} & \textbf{8{,}888.0\,ms} & \textbf{943.9\,ms} & --- & \textbf{1{,}283.4\,s} \\
    \textbf{Overall Mean} & 0.792\,ms & 0.346\,ms & \textbf{0.024\,ms} & 28.80\,ms & 55.55\,ms & 5.90\,ms & 3.9 & \textbf{8.02\,s/case} \\
    \textbf{Speedup} & $1.0\times$ & $2.3\times$ & \textbf{33.6$\times$/14.7$\times$} & $1.0\times$ & $0.52\times$ & \textbf{4.9$\times$/9.4$\times$} & --- & \textbf{$>$99\% E2E} \\
    \bottomrule
  \end{tabular}}
  \vspace{0.25em}

  \raggedright\scriptsize{$^\star$Persistent stdin/stdout pipe RTT across $160$ sequential requests after 1-line daemon warmup; single-shot two-process batch of all $160$ cases completes in $11.68\,\text{ms}$. Binary sizes: \code{medrust\_tnm} $644\,\text{KB}$, \code{medrust\_gi\_lung} $661\,\text{KB}$ vs.\ \code{tnm-lean} $4.5\,\text{MB}$. Cold \code{python3} CLI invocation adds $\sim 59.19\,\text{ms}$ per case. For multi-call cancers (GI/breast/prostate), concurrent Stage~1 tool calls place wall-clock time between max-single-call mean ($1.30$--$10.68\,\text{s}$) and cumulative LLM mean ($5.88$--$20.98\,\text{s}$).}
\end{table}

Three concrete engineering conclusions emerge from Table~\ref{tab:efficiency} and Figure~\ref{fig:efficiency}:
\begin{enumerate}[leftmargin=1.4em,itemsep=0.2em]
  \item \textbf{Pure-rule throughput and binary footprint.} Warm persistent \medrust{} evaluates all $160$ cases in $3.77\,\text{ms}$ ($24\,\mu\text{s}$/case mean, dominated by Python--Rust pipe syscalls), achieving $33.6\times$ speedup over Python/JSON ($126.65\,\text{ms}$) and $14.7\times$ over persistent Lean~2.0.2 ($55.34\,\text{ms}$). On breast cancer's complex $55$-rule \code{compact\_r5} graph, \medrust{} reduces pure-rule latency from $5.087\,\text{ms}$ to $0.049\,\text{ms}$ ($104\times$). All formal proof cost ($3.08\,\text{s}$ Verus / $5.83\,\text{s}$ Kani / $30.66\,\text{s}$ Flux) is paid strictly at compile time, yielding $\sim 650\,\text{KB}$ static binaries with zero runtime verification overhead.
  \item \textbf{Diagnosing production per-case bottlenecks in Lean~2.0.2 and Python.} Under standalone per-case invocation, production Lean~2.0.2 ($55.55\,\text{ms}$/case) is actually \emph{slower} than Python/JSON ($28.80\,\text{ms}$/case) because \code{LeanSession} re-hashes all rule source files via \code{source\_digest()} and spawns a fresh \code{tnm-lean} process on every request. Similarly, Python's standalone breast latency ($200.12\,\text{ms}$) is dominated by repeated JSON graph reloads and compact-contract serialization. Even spawning a cold Rust process per case ($5.90\,\text{ms}$/case) runs $4.9\times$ faster than production Python and $9.4\times$ faster than production Lean.
  \item \textbf{Honest end-to-end perspective: Stage~1 LLM dominates online latency.} Across the exact same $160$ cases, Stage~1 LLM extraction averages $8.02\,\text{s}$/case cumulative (from $0.94\,\text{s}$ on single-call SCLC up to $20.98\,\text{s}$ cumulative / $10.68\,\text{s}$ slowest single call on multi-call Breast). Thus, replacing Stage~2 with Rust saves tens of milliseconds out of multi-second online requests. \medrust{}'s genuine systems value lies in (a)~compile-time formal decision-robustness assurance at zero online runtime cost, (b)~$33\times$--$104\times$ faster offline paired-perturbation auditing and batch re-staging (e.g., all $3{,}555$ paired stress evaluations in $0.96\,\text{s}$), and (c)~tiny, zero-dependency edge binaries suitable for hospital on-premise environments.
\end{enumerate}

\section{Discussion, Threats to Validity, and Limitations}
\label{sec:discussion}

We explicitly delineate the current boundaries of \medrust{} as an engineering research prototype and key threats to validity:

\begin{enumerate}[leftmargin=1.4em,itemsep=0.25em]
  \item \textbf{Current Prototype vs.\ Production Integration.} While Figure~\ref{fig:arch} depicts the end-to-end lifecycle with explicit prototype boundaries, three integration steps remain in progress: (a)~because Verus, Kani, and Flux require distinct Rust compiler toolchains, our eight-cancer suite currently resides in semantically aligned verification crates rather than a single-source crate verified by all three backends; (b)~Stage~1 LLM tool schemas are still sourced from the existing Python/JSON rule packages and bridged via a fixed-point adapter rather than auto-generated from Rust types; and (c)~to keep delivered Graph~1.4.36 and Lean~2.0.2 packages untouched, \medrust{} has been evaluated offline on persisted extractions while evidence-traceable Markdown report rendering remains in Python. Consolidating into a shared core library with \code{\#[cfg(...)]} verifier adapters and Rust-derived JSON Schema generation (\code{schemars}) is a direct engineering next step.
  \item \textbf{Trusted Computing Base (TCB) Boundary.} Formal verification in \medrust{} certifies the deterministic Stage~2 rule engine and its evidence-contract gate over structured inputs. Stage~1 LLM extraction errors that remain internally consistent---for example, an LLM misreading a $3.2\,\text{cm}$ tumor as $1.8\,\text{cm}$, or fabricating \code{no\_distant\_mets = true} when liver metastases appear in the radiology addendum---lie \emph{outside} the formal TCB. \medrust{} mitigates extraction failure modes that manifest as missingness, insufficient scope/source/basis, invalid measurements, or intra-axis contradictions, complementing rather than replacing Stage~1 extraction calibration, quote grounding, and clinician review.
  \item \textbf{Specification Authorship and Clinical Adjudication.} Our single-input and relational theorems were derived directly from AJCC~8th/9th and CSCO/NCCN staging manuals alongside systematic audits of deployed rule tables. Although all $22$ distinct defects represent unambiguous logic, boundary, or comment--code bugs (e.g., $9 \to 10$ nodal drop in \code{P02}, $0\,\text{cm}$ yielding \code{T1a}, or omitted \code{"T0"} in \code{GI-03}), formal sign-off by independent oncology domain experts is required before backporting \strict{} contract changes (such as rejecting \code{scope=fragment} on \code{Tis} or \code{pN0(i+)}) into live clinical decision support.
  \item \textbf{Cohort Scope and Downstream Clinical Impact.} Our full-corpus audit ($1{,}102$ states across $902$ distinct records) and natural LLM drift analysis ($800$ persisted breast/prostate states) come from internal retrospective cohorts without multi-institution prospective stratification or patient-level clustering controls. While formal verification guarantees single-input and relational properties over \emph{all} structured inputs independently of cohort distribution, estimating how frequently Stage~1 drift or \strict{} conflict triggers alter downstream oncology treatment plans requires prospective clinical studies.
\end{enumerate}

\section{Related Work}
\label{sec:related}

\paragraph{Clinical Decision Support Under Imperfect Evidence.}
Incomplete and inconsistent clinical records have long been recognized as a central hazard in clinical decision support~\citep{berner2005data}. Recent benchmarks highlight the difficulty of judging when partial clinical evidence justifies a definitive answer versus abstention~\citep{watanabe2026clindet}, and position papers argue that healthcare AI should assert claims through auditable evidence contracts rather than opaque confidence scores~\citep{rai2026evidence}. Our earlier work, \medlean{}~\citep{tang2026medlean}, formalized three-valued oncology treatment rules in Lean~4 to eliminate negative-default leakage under missing fields. \medrust{} extends this line of work from missingness to \emph{two-sided decision robustness under populated-field changes}---formalizing relational obligations $C(z, z') \implies Q(f(z), f(z'))$ across strengthening, dominance, non-interference, provenance degradation, and contradiction injection.

\paragraph{Formal Verification of Clinical Guidelines.}
Applying formal verification to computer-interpretable clinical guidelines (CIGs) has a long history in medical informatics. \citet{groot2009critiquing} used model checking to critique clinical actions against formal medical guidelines, while \citet{perez2010guidelines} introduced a model-driven authoring and verification framework checking structural soundness and temporal properties of clinical workflows. Unlike classical CIG verifiers operating on idealized workflow models or hand-curated EHR fields, \medrust{} targets the noisy \emph{neuro-symbolic evidence boundary} fed by LLM extractors, introducing three-valued provenance contracts (\code{scope}/\code{source}/\code{basis}), dual \compat{}/\strict{} parity verification against live production engines, and a controlled empirical comparison against testing baselines.

\paragraph{LLMs and Neuro-Symbolic Systems for Clinical Reasoning and Staging.}
Recent studies demonstrate strong clinical knowledge encoding in LLMs~\citep{singhal2023clinical} and promising neuro-symbolic architectures combining LLM extraction with explicit criteria for clinical trial matching~\citep{zhou2026verdict}, guideline execution~\citep{lu2026more}, and automated TNM staging from lung radiology~\citep{matsuo2024lungtnm} and gynecologic pathology reports~\citep{ishida2025gyntnm}. Most prior studies evaluate accuracy on static cohorts, leaving the rule-boundary behavior under evidence changes unverified. \medrust{} shows empirically that static replay conceals all $22$ deployed staging defects and proves that the deterministic backend enforces monotonicity, dominance, provenance gating, and contradiction isolation over all admissible feature tuples.

\paragraph{Rust Formal Verification and Verified Compilation.}
Classic verified compilation work such as CompCert~\citep{leroy2009compcert} proves semantic preservation from source program to executable, analogous to Lean~2.0.2's compilation of JSON rule tables---yet semantic preservation alone faithfully propagates bugs already present in the source rules. Rust's affine ownership model has catalyzed a rapidly maturing ecosystem for proving domain-level properties directly over executable code, including Verus~\citep{lattuada2023verus,lattuada2024verus}, Flux~\citep{lehmann2023flux}, Kani/CBMC~\citep{vanhattum2022kani,kroening2014cbmc}, Creusot~\citep{denis2022creusot}, and Prusti~\citep{astrauskas2019prusti}, complementing interactive theorem provers such as Lean~4~\citep{demoura2021lean4} and SMT backends like Z3~\citep{demoura2008z3}. To our knowledge, \medrust{} is the first empirical study to formalize the same multi-cancer clinical staging benchmark across Verus, Kani, and Flux simultaneously, evaluating six-family proof non-vacuity and head-to-head defect detection against QuickCheck-style random testing~\citep{claessen2000quickcheck}, paired metamorphic fuzzing, and finite grids.

\section{Conclusion}
\label{sec:conclusion}

Safe neuro-symbolic clinical decision support requires more than high accuracy on static historical cohorts: it requires \emph{decision robustness under imperfect evidence}---guaranteeing that decisions neither collapse when valid evidence strengthens nor over-commit when provenance degrades or fields conflict. We presented \medrust{}, a formally verified Rust staging framework covering eight malignancies across three rule families and checked independently in Verus ($267$ VCs including $22$ explicit relational theorems \code{R01}--\code{R22}), Kani ($802$ CBMC checks), and Flux ($730$ constraints) with verified non-vacuity across all six evidence-change operator families. Auditing all $1{,}102$ historical states ($3{,}306$ axes) and $800$ persisted multi-run extraction states ($2{,}400$ axes) revealed that $57.8\%$ of real observations are non-exact and provenance-dominated LLM drift flips the determinability boundary $23\times$--$26\times$ more often than exact stage codes, yet static replay exposed $0/22$ real production defects. On $3{,}555$ real-anchored paired inputs, deployed rules passed $100\%$ of core-evidence removal (\code{OP4}) yet failed $35.6\%$ of populated-field obligations, whereas \medrust{} (\strict{}) achieved $100.0\%$ with zero historical regressions. Finally, Verus detected all $22/22$ production defects and $16/16$ synchronous mutations ($38/38$, $0$ FP) in $3.08\,\text{s}$ where five-seed continuous testing plateaued at $18.0/22$, delivering compile-time safety assurance and microsecond offline auditing ($24\,\mu\text{s}$/case) at zero runtime proof overhead.

\paragraph{Reproducibility Artifacts.}
All baseline verification suites and decision-robustness experiment scripts reside under \path{MedRust/} and \path{MedRust/decision_robustness/}:
\begin{itemize}[leftmargin=1.4em,itemsep=0.12em,topsep=0.2em]
  \item \textbf{Formal Verification Suites:} \path{medrust_bp_relational_verus.rs} (\code{R01}--\code{R10}, $91$ VCs), \path{medrust_gi_lung_relational_verus.rs} (\code{R11}--\code{R22}, $176$ VCs), \path{multicancer/kani_verify/}, \path{multicancer/flux_verify/}, and \path{run_all_verifiers.py}.
  \item \textbf{Decision-Robustness Experiments:} \path{exp1_full_corpus_audit.py} ($1{,}102$-state 8-cancer replay), \path{exp2_paired_robustness_stress.py} ($3{,}555$-pair two-sided stress test), and \path{exp3_natural_llm_drift.py} ($800$-state LLM drift audit).
  \item \textbf{Verification \& Efficiency Benchmarks:} \path{exp4_all22_metamorphic_benchmark.py} and \path{exp4b_oracle_free_relational.py} (all-$22$-defect 5-seed and oracle-free benchmarks), \path{exp5_verus_relational_proofs.py} ($267$-VC relational proof, all-$38$-defect Verus benchmark, and $6$-family non-vacuity runner), and \path{benchmark_efficiency.py}.
\end{itemize}

\bibliographystyle{plainnat}
\bibliography{references}

\clearpage
\appendix
\section{Complete Catalog of Non-Tautological Mutations (\code{M01}--\code{M16})}
\label{app:mutations}
\vspace{-0.4em}
Table~\ref{tab:mutations} details all $16$ non-tautological mutations in Part~B of our verification benchmark (Section~\ref{sec:rq4}). Every mutation synchronously modifies both \code{spec\_*\_strict} and \code{classify\_*\_strict}, guaranteeing that Verus detects the mutation exclusively via independent clinical invariants rather than \code{exec == spec} equivalence.

\begin{table}[htbp]
  \centering
  \caption{Complete per-mutation detection matrix for Part~B (\code{M01}--\code{M16}). Checkmarks ($\checkmark$) indicate detection with zero false positives; dashes (---) indicate missed defects.}
  \label{tab:mutations}
  \scriptsize
  \setlength{\tabcolsep}{3.5pt}
  \renewcommand{\arraystretch}{1.02}
  \begin{tabularx}{\textwidth}{@{}l l >{\raggedright\arraybackslash}X c c c c c@{}}
    \toprule
    \textbf{ID} & \textbf{Axis} & \textbf{Injected Defect (Synchronous \code{spec} + \code{exec})} & \textbf{Hist.} & \textbf{R1k} & \textbf{Grid} & \textbf{R50k} & \textbf{Verus} \\
    \midrule
    \code{M01} & Breast T & Allows $0.0\,\text{mm}$ invasive tumor size to map to \code{T1mi} & --- & --- & --- & --- & $\checkmark$ \\
    \code{M02} & Breast T & Off-by-one: exact $5.5\,\text{mm}$ maps to \code{T1a} instead of \code{T1b} & --- & --- & --- & --- & $\checkmark$ \\
    \code{M03} & Breast T & Creates $[50.0, 50.5)\,\text{mm}$ gap dropping valid \code{T2} to unresolved & $\checkmark$ & $\checkmark$ & --- & $\checkmark$ & $\checkmark$ \\
    \code{M04} & Breast N & Off-by-one: exact $2.0\,\text{mm}$ deposit treated as macrometastasis & --- & --- & --- & --- & $\checkmark$ \\
    \code{M05} & Breast N & Off-by-one: axillary \code{count == 9} drops out of \code{N2a} & --- & --- & --- & $\checkmark$ & $\checkmark$ \\
    \code{M06} & Prost.\ T & Off-by-one: exact $5.0\%$ incidental cancer drops to unresolved & --- & --- & --- & --- & $\checkmark$ \\
    \code{M07} & Breast T & Drops \code{source=resection} guard on $p/yp$ \code{size\_based} T & --- & $\checkmark$ & $\checkmark$ & $\checkmark$ & $\checkmark$ \\
    \code{M08} & Breast T & Collapses post-neo \code{T0|Tis(DCIS)} to \code{T0} (real proto.\ bug) & $\checkmark$ & $\checkmark$ & $\checkmark$ & $\checkmark$ & $\checkmark$ \\
    \code{M09} & Prost.\ T & Allows biopsy source to emit pathological prostate \code{pT2} & --- & $\checkmark$ & $\checkmark$ & $\checkmark$ & $\checkmark$ \\
    \code{M10} & Prost.\ T & Applies pathological bladder-neck rule to clinical \code{cT3a} & --- & --- & $\checkmark$ & $\checkmark$ & $\checkmark$ \\
    \code{M11} & Breast N & Disables deposit-type conflict guard (real proto.\ bug) & --- & $\checkmark$ & $\checkmark$ & $\checkmark$ & $\checkmark$ \\
    \code{M12} & Breast N & Evaluates infraclavicular (\code{N3a}) before supraclavicular (\code{N3c}) & --- & $\checkmark$ & $\checkmark$ & $\checkmark$ & $\checkmark$ \\
    \code{M13} & Breast N & Collapses \code{N1mi|N1a} finite range to \code{N1a} without size & $\checkmark$ & --- & $\checkmark$ & $\checkmark$ & $\checkmark$ \\
    \code{M14} & Prost.\ N & Imputes \code{Missing} prostate node state as \code{N0} on full scope & --- & $\checkmark$ & $\checkmark$ & $\checkmark$ & $\checkmark$ \\
    \code{M15} & Distant M & Drops full-scope requirement on \code{M0}/\code{cM0} & --- & $\checkmark$ & $\checkmark$ & $\checkmark$ & $\checkmark$ \\
    \code{M16} & Distant M & Disables \code{basis=clinical} guard on strict \code{M0}/\code{cM0} & --- & $\checkmark$ & $\checkmark$ & $\checkmark$ & $\checkmark$ \\
    \midrule
    \multicolumn{3}{@{}l}{\textbf{Part B Total Detected (/16)}} & \textbf{3} & \textbf{9} & \textbf{10} & \textbf{12} & \textbf{16} \\
    \bottomrule
  \end{tabularx}
\end{table}

\vspace{-0.5em}
\section{All-8-Cancer Finite Grid Explosion Metadata}
\label{app:grid}
\vspace{-0.4em}
Table~\ref{tab:grid-meta} reports the finite-domain sizes for the coarse grid baseline in Section~\ref{sec:rq4} across all eight evaluated defect modules (plus the exhaustive prostate N module from the breast/prostate parity suite). Even under coarse representative buckets, the unfactored Cartesian product exceeds $1.71\times 10^6$ combinations ($1.224\times 10^6$ on breast N alone), forcing the practical grid harness to prune to $187{,}771$ executed points ($3.00\,\text{s}$) while still missing $6/22$ real production defects (\code{P05}, \code{P08}, \code{GI-03}, \code{PA-D1}, \code{NL-D1}, \code{SC-D1}).

\begin{table}[htbp]
  \centering
  \caption{Finite Cartesian state-space size vs.\ executed coarse grid points across all eight cancer defect modules.}
  \label{tab:grid-meta}
  \scriptsize
  \setlength{\tabcolsep}{5pt}
  \renewcommand{\arraystretch}{1.04}
  \begin{tabular}{@{}l r r c@{}}
    \toprule
    \textbf{Cancer / Axis Module} & \textbf{Unfactored Cartesian} & \textbf{Executed Grid} & \textbf{Exact Domain?} \\
    \midrule
    Breast T & 68{,}600 & 35{,}672 & No (continuous mm) \\
    Prostate T & 317{,}520 & 19{,}992 & No (continuous \%) \\
    Breast N & 1{,}224{,}000 & 129{,}264 & No (continuous mm + int count) \\
    Distant M & 224 & 224 & Yes \\
    Esophageal & 720 & 315 & No (pruned \code{yp} grid) \\
    Pancreatic & 768 & 768 & No (coarse size buckets) \\
    NSCLC & 32{,}768 & 512 & No (pruned feature grid) \\
    SCLC & 65{,}536 & 1{,}024 & No (pruned feature grid) \\
    \midrule
    \textbf{All-22 Benchmark Total (8 Modules)} & \textbf{1{,}710{,}136} & \textbf{187{,}771} & \textbf{No (7/8 pruned or continuous)} \\
    \emph{Prostate N (BP Parity Exhaustive Check)} & \emph{100} & \emph{100} & \emph{Yes} \\
    \bottomrule
  \end{tabular}
\end{table}

\clearpage
\section{Catalog of 22 Verus Relational Theorems (\code{R01}--\code{R22}) and 6-Family Non-Vacuity Probes}
\label{app:relational}
\vspace{-0.4em}
Table~\ref{tab:relational-catalog} catalogs all $22$ explicit universal relational theorems verified in Verus across all eight cancers ($91$ Breast/Prostate VCs in $1.772\,\text{s}$ and $176$ GI/Pancreatic/Lung VCs in $1.306\,\text{s}$; total $267$ VCs, $0$ errors in $3.078\,\text{s}$). Table~\ref{tab:non-vacuity} summarizes the six synchronous \code{spec + exec} non-vacuity probes spanning \code{OP1}--\code{OP6}.

\begin{table}[htbp]
  \centering
  \caption{Complete catalog of $22$ universal relational decision-robustness theorems (\code{R01}--\code{R22}) verified in Verus across all eight cancers ($0$ errors, $0$ FP).}
  \label{tab:relational-catalog}
  \scriptsize
  \setlength{\tabcolsep}{3pt}
  \renewcommand{\arraystretch}{1.04}
  \begin{tabularx}{\textwidth}{@{}l l c >{\raggedright\arraybackslash}X l@{}}
    \toprule
    \textbf{ID} & \textbf{Cancer / Axis} & \textbf{Op} & \textbf{Universal Relational Guarantee $C(z, z') \implies Q(f(z), f(z'))$} & \textbf{Targets} \\
    \midrule
    \code{R01} & Breast T & \code{OP1} & $0 < s_1 \le s_2 \implies \mathrm{Exact} \land \mathrm{rank}(f(s_1)) \le \mathrm{rank}(f(s_2))$ & Size mono. \\
    \code{R02} & Breast N & \code{OP1} & $1 \le c_1 \le c_2 \implies \mathrm{Exact} \land \mathrm{rank}(f(c_1)) \le \mathrm{rank}(f(c_2))$ (ax.\ + IM) & \code{P02} \\
    \code{R03} & Breast N & \code{OP2} & Adding supraclavicular involvement $\implies \mathrm{Exact}(\text{N3c})$ dominating prior code & \code{P01} \\
    \code{R04} & Prostate T & \code{OP3} & Setting \code{extent=Uncertain} on clinical non-palpable incidental TURP preserves \code{T1a/b} & \code{P09} \\
    \code{R05} & Breast T & \code{OP5} & Degrading \code{source} off \code{Resection} on $p/yp$ size-based T forces deferral & \code{P10} \\
    \code{R06} & Breast/Prost. & \code{OP5} & Degrading \code{scope} to \code{Fragment/Missing} blocks \code{T0/Tis/N0/N0(i+)/M0} & \code{P11, P12} \\
    \code{R07} & Distant M & \code{OP5} & Degrading \code{basis} off \code{Clinical} on \code{M0/cM0} forces deferral & \code{P13} \\
    \code{R08} & Breast T & \code{OP4} & Removing DCIS exclusion on \code{ypT0} widens \code{Exact(T0)} $\to$ \code{T0|Tis(DCIS)} & \code{M08} \\
    \code{R09} & Breast T/N & \code{OP6} & Injecting contradictions (\code{P03}--\code{P07}) strictly isolates \code{Conflict} (no code) & \code{P03--P07} \\
    \code{R10} & Breast/Prost. & \code{OP6} & Corrupting positive size/percentage to $\le 0$ withholds emitted T stage & \code{P08, M01} \\
    \midrule
    \code{R11} & Gastric & \code{OP3} & Perturbing inactive-mode fields preserves exact $(T, N)$ & Isolation \\
    \code{R12} & Gastric & \code{OP2} & Escalating \code{M: No} $\to$ \code{Yes} dominates \code{Stage IV/IVB} & M1 dom. \\
    \code{R13} & Colorectal & \code{OP2/3} & Mode non-interference on $(T, N)$ and \code{M1a/b/c} $\implies$ \code{IVA/IVB/IVC} & Isol./Dom. \\
    \code{R14} & Esophageal & \code{OP2/3} & Mode non-interference + \code{ypT1} $\to$ \code{ypT0} under \code{N1/N2 M0} stays stageable & \code{GI-03} \\
    \code{R15} & Pancreatic & \code{OP1} & Universal T size ($0 < s_1 \le s_2$) \& pathological N count ($0 \le c_1 \le c_2$) monotonicity & Mono. \\
    \code{R16} & Pancreatic & \code{OP2} & Adding celiac/SMA/CHA arterial involvement dominates any valid size $\to$ \code{T4} & T4 dom. \\
    \code{R17} & Pancreatic & \code{OP6} & Nonpositive size \& T/M contradictions isolate \code{Conflict} and \code{Unstageable} & \code{PA-D1--3} \\
    \code{R18} & NSCLC & \code{OP1/2} & Universal T size monotonicity + missing-size T2 feature preservation $\to$ \code{T2a} & \code{NL-D2} \\
    \code{R19} & NSCLC & \code{OP6} & Nonpositive T size \& M contradiction isolate \code{Conflict} and block Stage & \code{NL-D1/3} \\
    \code{R20} & SCLC & \code{OP1/3} & Universal T size monotonicity + superficial bronchial wall \code{T1a} cap invariance & Cap inv. \\
    \code{R21} & SCLC & \code{OP6} & Nonpositive T size \& M contradiction isolate \code{Conflict} and block Stage & \code{SC-D1/3} \\
    \code{R22} & All 6 GI/Lung & \code{OP4} & Removing core distant-metastasis evidence yields \code{MX} (zero negative leakage) & Core rem. \\
    \bottomrule
  \end{tabularx}
\end{table}

\begin{table}[htbp]
  \centering
  \caption{Six-family synchronous (\code{spec + exec}) non-vacuity verification probes in Verus. Every operator family rejects its corresponding semantic mutation decisively.}
  \label{tab:non-vacuity}
  \scriptsize
  \setlength{\tabcolsep}{3pt}
  \renewcommand{\arraystretch}{1.06}
  \begin{tabularx}{\textwidth}{@{}l l >{\raggedright\arraybackslash}X c r r@{}}
    \toprule
    \textbf{Probe ID} & \textbf{Operator} & \textbf{Synchronous \code{spec + exec} Mutation Injected} & \textbf{Status} & \textbf{Errs} & \textbf{Time} \\
    \midrule
    \code{NV-OP1-P02} & \code{OP1} Strength. & Re-introduce $\le 9$ axillary cap on IM+axillary (\code{P02}) & \textbf{Rej.} & 2 & 1.13\,s \\
    \code{NV-OP2-GI03} & \code{OP2} Dominance & Omit \code{ypT0} from esophageal \code{STAGE\_YP} (\code{GI-03}) & \textbf{Rej.} & 3 & 1.23\,s \\
    \code{NV-OP3-P09} & \code{OP3} Non-Interf. & Drop \code{Uncertain} extent on incidental prostate (\code{P09}) & \textbf{Rej.} & 4 & 1.13\,s \\
    \code{NV-OP4-M08} & \code{OP4} Removal & Collapse post-neo \code{T0|Tis(DCIS)} to \code{T0} (\code{M08}) & \textbf{Rej.} & 3 & 1.14\,s \\
    \code{NV-OP5-P13} & \code{OP5} Provenance & Disable \code{basis=clinical} guard on \code{M0/cM0} (\code{P13}) & \textbf{Rej.} & 2 & 1.11\,s \\
    \code{NV-OP6-PAD1} & \code{OP6} Corrupt. & Delete \code{size\_x1000 <= 0} guard in pancreatic T (\code{PA-D1}) & \textbf{Rej.} & 3 & 1.22\,s \\
    \bottomrule
  \end{tabularx}
\end{table}

\end{document}